\documentclass[10pt,twocolumn,letterpaper]{article}

\usepackage[pagenumbers]{cvpr} 

\usepackage{xcolor}

\usepackage[export]{adjustbox}
\usepackage{threeparttable}
\usepackage{subcaption} 
\usepackage{multirow}
\usepackage[inline]{enumitem} 
\usepackage{newfloat}
\usepackage{listings}
\usepackage{colortbl}
\usepackage{arydshln}
\usepackage{amsfonts}
\usepackage{wrapfig}
\usepackage{amssymb}
\usepackage{pifont}
\usepackage{float}
\usepackage{bbm}
\usepackage{bm}
\usepackage{mathrsfs}  
\usepackage{tabularx}
\usepackage{graphicx}
\usepackage{fontawesome} 
\usepackage{simpleicons}
\usepackage{algorithm}
\usepackage{algorithmic}
\usepackage{balance} 

\usepackage{titletoc} 
\usepackage[T1]{fontenc}

\definecolor{mygray}{gray}{.9}
\definecolor{mygreen}{RGB}{93,173,85}
\definecolor{logocolor}{RGB}{0,207,205}
\definecolor{mycitecolor}{HTML}{3498DC}
\definecolor{mylinkcolor}{HTML}{E74D3B}
\definecolor{myurlcolor}{HTML}{980000}
\definecolor{mywarning}{RGB}{233,144,61}
\definecolor{mydarkgreen}{HTML}{6a994e}
\definecolor{green(pigment)}{rgb}{0.0, 0.65, 0.31}

\definecolor{DarkBlue}{RGB}{64,101,149}
\definecolor{azure}{rgb}{0.0, 0.5, 1.0}
\definecolor{gray}{rgb}{0.3, 0.3, 0.3}
\definecolor{DarkGreen}{RGB}{42,110,63}
\definecolor{DarkYellow}{RGB}{191,144,0}
\definecolor{DarkRed}{rgb}{0.6, 0, 0}

\usepackage[colorlinks=true,linkcolor=mylinkcolor,citecolor=mycitecolor,urlcolor=myurlcolor]{hyperref}

\newcommand{\Section}{\textcolor{mylinkcolor}{\S}}

\newcolumntype{x}[1]{>{\centering\arraybackslash}p{#1pt}}
\newcolumntype{Y}{>{\centering\arraybackslash}X}
\definecolor{ablationgain}{RGB}{0,139,82}
\definecolor{ablationloss}{RGB}{183,55,55}

\usepackage[most]{tcolorbox}
\tcbuselibrary{theorems}
\definecolor{lightgray}{gray}{.9}
\definecolor{deepgray}{gray}{.8}
\tcbset{highlight math/.append style={left=0mm,right=0mm,top=0mm,bottom=0mm, colframe=white}}

\makeatletter
\newcommand{\thickhline}{%
    \noalign {\ifnum 0=`}\fi \hrule height 1pt
    \futurelet \reserved@a \@xhline
}



\newcommand{\pub}[1]{{\color{gray}{\fontsize{4.5}{6}\selectfont {[{#1}]}}}}

\usepackage{xspace}
\makeatletter
\DeclareRobustCommand\onedot{\futurelet\@let@token\@onedot}
\def\@onedot{\ifx\@let@token.\else.\null\fi\xspace}
\def\eg{\textit{e.g}\onedot}

\definecolor{darksalmon}{rgb}{0.91, 0.59, 0.48}
\definecolor{emerald}{rgb}{0.31, 0.78, 0.47}
\definecolor{green(pigment)}{rgb}{0.0, 0.65, 0.31}
\definecolor{amaranth}{rgb}{0.9, 0.17, 0.31}
\definecolor{iris}{rgb}{0.35, 0.31, 0.81}
\definecolor{uu}{rgb}{0.95, 0.51, 0.51}
\definecolor{spirodiscoball}{rgb}{0.06, 0.75, 0.99}

\usepackage{bbding}

\definecolor{myblue}{HTML}{4594c1}
\definecolor{oursblue}{HTML}{4682b4}

\definecolor{cvprblue}{rgb}{0.21,0.49,0.74}

\def\confName{CVPR}
\def\confYear{2027}

\title{Unifying Training-Free Underwater Open-Vocabulary Segmentation with SAM3}

\author{
Heyu Sun,\enspace
Hao Zhu,\enspace
Xinyuan Liu,\enspace
Wei Zhang,\enspace
Wenbin Liao,\enspace
Feng Dai\\[3pt]
{\tt\small sunheyu25s@ict.ac.cn}
}

\begin{document}
\maketitle

\begin{abstract}

Comprehensive underwater scene understanding requires perceiving targets at both instance and semantic levels. While the recent Segment Anything Model 3 (SAM3) offers a promising foundation for training-free underwater open-vocabulary segmentation (TF-UOVS), directly applying it to complex aquatic environments yields suboptimal results. Our analysis reveals that evaluating text prompts in isolation induces target-level category misidentification and redundant masks alongside scene-level pixel assignment conflicts. To bridge this gap, we propose \textbf{UOVSAM}, a unified training-free framework that turns isolated SAM3 proposals into consistent predictions. Specifically, \textit{Vocabulary-Wide Regional Calibration} leverages frozen SigLIP2 to re-evaluate candidate regions across the full vocabulary, coupling semantic likelihood with geometric objectness. Building on this, \textit{Collaborative Instance Arbitration} eliminates duplicate masks via category-aligned priority decay, while \textit{Collaborative Semantic Aggregation} fuses regional distributions with local crop completion and contextual responses to resolve pixel ownership across overlapping targets and background boundaries. Extensive experiments on MARIS and UOVSBench demonstrate that UOVSAM significantly outperforms existing methods across both instance and semantic segmentation tasks without extra training. \href{https://github.com/1upsteam1/UOVSAM}{\textcolor{myurlcolor}{Our code will be available on GitHub~\faGithub.}}

\end{abstract}
\section{Introduction}
\label{sec:intro}

\begin{figure}[!t]
  \centering
  \includegraphics[width=\columnwidth]{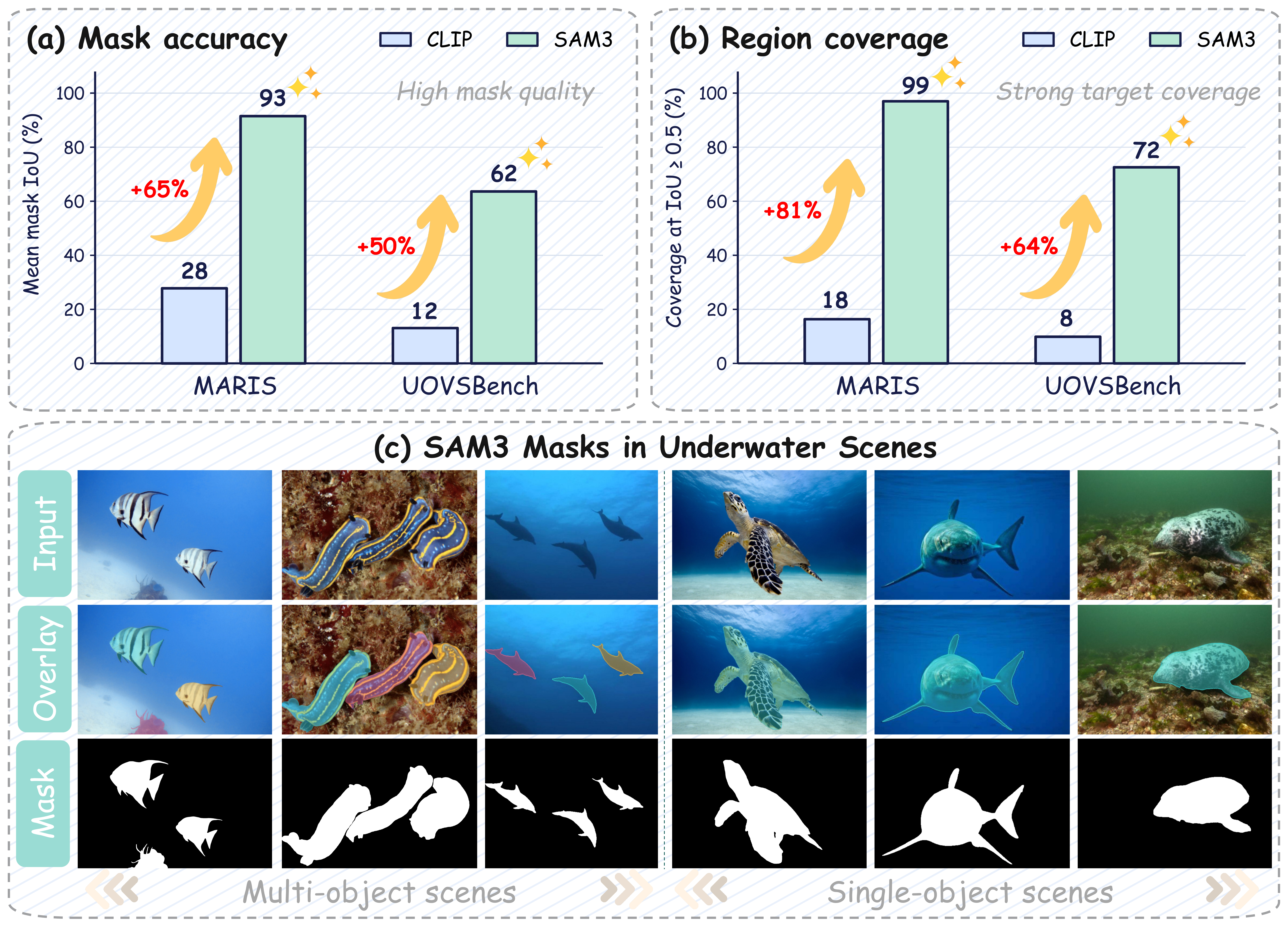}  
\caption{\textbf{Spatial localization of SAM3 in underwater scenes.} (a) Mask accuracy: superior mean mask IoU. (b) Region coverage: strong target coverage at $\text{IoU} \ge 0.5$. (c) Qualitative results: precise masks across multi-object and single-object scenes.}

  \label{fig:intro1}
\end{figure}


\begin{figure*}[!t]
  \centering
  \includegraphics[width=\textwidth]{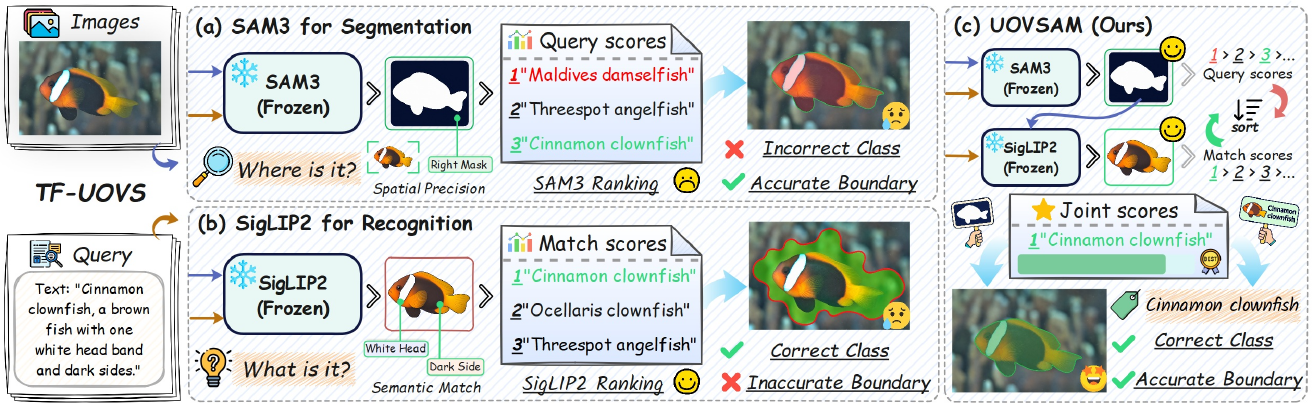}  
    \caption{\textbf{Complementary foundation priors in TF-UOVS.} (a) SAM3 for segmentation: exceptional spatial precision with erroneous category ranking under isolated prompts. (b) SigLIP2 for recognition: accurate vocabulary-wide semantic alignment with coarse object boundaries. (c) UOVSAM (Ours): collaborative joint scoring that simultaneously achieves correct classification and accurate boundaries.}

  \label{fig:intro2}
\end{figure*}



Accurately recognizing and segmenting underwater organisms is fundamental to marine biodiversity assessment and autonomous underwater perception~\cite{suim,coralscop}. 
To achieve this goal, existing efforts predominantly rely on fully supervised learning paradigms that train specialized models using precise pixel-level annotations over a predefined set of categories~\cite{suim,watermask,caveseg,uissnet,yi2024camrcnn,usis10k,ge2025dinet,uwsegformer}.
However, curating such dense labels is notoriously labor-intensive and demands costly marine expert knowledge~\cite{coralscop}, while the resulting closed-set models inherently fail to generalize to unseen species in open waters.
In light of this, training-free underwater open-vocabulary segmentation (TF-UOVS) has emerged as a compelling direction to overcome these supervision bottlenecks.
To this end, several pioneering studies modulate off-the-shelf vision foundation models (\eg, CLIP~\cite{clip}) to perceive diverse underwater organisms without any additional training or manual annotation~\cite{sclip,clearclip,proxyclip,uovsbench,corrclip}.
Despite notable progress, these approaches still suffer from unsatisfactory segmentation accuracy and remain incapable of achieving unified segmentation across both instance and semantic levels.

The recently introduced SAM3~\cite{sam3} offers a promising foundation for achieving accurate and unified TF-UOVS.
Empowered by large-scale pre-training, a frozen SAM3 extends promptable segmentation to text concepts while preserving strong spatial priors for boundary delineation.
As shown in \textcolor{mylinkcolor}{Figure~\ref{fig:intro1}}, it achieves superior mask accuracy \textcolor{mylinkcolor}{(a)} and comprehensive target region coverage \textcolor{mylinkcolor}{(b)}, producing crisp object masks across diverse underwater scenes \textcolor{mylinkcolor}{(c)}.
In principle, when prompted with target category names, it can function as a universal segmenter that generates both individual instance masks and dense semantic predictions within a single architecture, bypassing the need for costly in-domain fine-tuning.
In practice, however, directly applying SAM3 to complex underwater environments falls far short of this theoretical promise.

In particular, because SAM3 evaluates each text prompt in isolation and prioritizes class-agnostic boundary cues during pre-training, its semantic discrimination degrades severely under underwater optical distortion. As illustrated in \textcolor{mylinkcolor}{Figure~\ref{fig:intro2}(a)}, while strong edge sensitivity enables SAM3 to delineate the target contour with exceptional spatial precision, querying concepts independently without vocabulary-wide comparison leaves the model vulnerable to degraded underwater features and yields top confidence scores for erroneous categories such as \texttt{Maldives damselfish} and \texttt{Threespot angelfish}. Conversely, the contrastive vision-language model SigLIP2~\cite{siglip2} excels at cross-modal alignment by jointly comparing visual representations against the entire candidate vocabulary. As shown in \textcolor{mylinkcolor}{Figure~\ref{fig:intro2}(b)}, this discriminative pre-training enables SigLIP2 to capture fine-grained biological attributes despite severe color attenuation and accurately rank \texttt{Cinnamon clownfish} as the top match. Nevertheless, optimizing for holistic semantic alignment lacks dense pixel-level priors and results in inaccurate segmentation boundaries. Consequently, deploying either foundation model alone is fundamentally suboptimal, as effective TF-UOVS demands simultaneously excelling at both the instance and semantic levels.

Motivated by this insight, we propose \textbf{UOVSAM}, a unified training-free framework that synergizes the complementary foundation priors of SAM3 and SigLIP2 to establish globally consistent underwater scene interpretations. As illustrated in \textcolor{mylinkcolor}{Figure~\ref{fig:intro2}(c)}, our core design bridges boundary-sensitive spatial discovery with \textit{Vocabulary-Wide Regional Calibration} across both the instance and semantic levels. Specifically, at the instance level, we introduce \textit{Collaborative Instance Arbitration} over SAM3's localized mask proposals to resolve category misidentification and mask redundancy. By matching candidate regions against fine-grained underwater descriptions across the entire vocabulary, UOVSAM integrates SAM3's geometric objectness with SigLIP2's semantic likelihood into unified regional compatibility scores. This category-aligned priority decay recalibrates each proposal toward its optimal biological category while suppressing duplicate predictions and preserving accurate object boundaries. Furthermore, at the semantic level, we propose \textit{Collaborative Semantic Aggregation} to fuse these calibrated region-level probability distributions into dense pixel-level semantic evidence, eliminating scene-wide pixel assignment conflicts. Combining multi-region consensus with local crop completion and contextual response pooling naturally arbitrates spatial ownership across overlapping organisms and complex benthic transitions, enabling UOVSAM to seamlessly unify underwater open-vocabulary instance and semantic segmentation without additional training.

We evaluate \textbf{UOVSAM} on the MARIS~\cite{maris} benchmark for open-vocabulary instance segmentation (OVIS) and the UOVSBench~\cite{uovsbench} benchmark for open-vocabulary semantic segmentation (OVSS). 
Without any in-domain training, UOVSAM significantly outperforms existing training-free and cross-domain baselines on both tasks, and even surpasses specialized fully supervised models on MARIS. Our main contributions are summarized below.

\begin{itemize}
    \item We pinpoint the core bottlenecks of zero-shot SAM3 in complex underwater scenes, revealing that evaluating text prompts in isolation induces target-level category misidentification and instance redundancy alongside scene-level pixel assignment conflicts.
    \item We propose \textbf{UOVSAM}, a unified training-free framework that synergizes SAM3's boundary-sensitive spatial priors with SigLIP2's vocabulary-wide regional calibration, coordinating instance-level priority arbitration and pixel-level semantic aggregation within a single pipeline.
    \item Extensive experiments demonstrate that UOVSAM achieves state-of-the-art training-free performance on both OVIS and OVSS benchmark, validating its strong accuracy and generalization across diverse marine environments.
\end{itemize}

\section{Related Work}

\textbf{Underwater Segmentation.}
Underwater scene segmentation has progressed alongside dedicated benchmarks and specialized architectures. Early datasets such as SUIM~\cite{suim}, UDD~\cite{udd}, MAS3K~\cite{mas3k}, and DUT-USEG~\cite{dutuseg} established foundational benchmarks for aquatic semantic understanding, while subsequent efforts including UIEBD~\cite{uiebd}, UIIS~\cite{watermask}, UIIS10K~\cite{uiis10k}, USIS10K~\cite{usis10k}, Seaclear~\cite{seaclear}, and USIS16K~\cite{usis16k} expanded evaluation to complex instance and salient object segmentation. Recently, MARIS~\cite{maris} and UOVSBench~\cite{uovsbench} further advanced marine instance and open-vocabulary segmentation across diverse underwater environments. Methodologically, early approaches adapted FCN and U-Net architectures~\cite{fcn, unet} to mitigate light absorption, color attenuation, and scattering through low-level enhancement~\cite{watergan} or multi-scale attention fusion, as in $\text{U}^2$-Net~\cite{u2net}, MASNet~\cite{masnet}, and TC-USOD~\cite{tcusod}. Later works incorporated Transformer backbones~\cite{transformer, detr, queryinst, mask2former, segformer} and domain priors to improve generalization under variable visibility, represented by WaterMask~\cite{watermask}, UWSegFormer~\cite{uwsegformer}, UISS-Net~\cite{uissnet}, and CaveSeg~\cite{caveseg}. Recently, vision foundation models such as CLIP~\cite{clip}, SAM~\cite{sam}, and SAM2~\cite{sam2} have been adapted to underwater scenes via domain fine-tuning or multimodal prompting in CoralSCOP~\cite{coralscop} and MarineInst~\cite{marineinst, marinegpt}. Despite this progress, existing underwater methods rely on closed-set training, external manual prompts, or task-specific architectures. In contrast, UOVSAM unifies underwater open-vocabulary instance and semantic segmentation in a completely training-free manner.

\textbf{Training-Free Open-Vocabulary Segmentation.}
While supervised open-vocabulary methods such as FreeSeg~\cite{freeseg}, SAN~\cite{san}, ODISE~\cite{odise}, SCAN~\cite{scan}, CAT-Seg~\cite{catseg}, and ERR-Seg~\cite{errseg} require mask-level training on terrestrial datasets, training-free open-vocabulary segmentation directly leverages pre-trained vision-language models~\cite{clip, siglip2} for dense prediction without fine-tuning. Initial works such as MaskCLIP~\cite{maskclip} mapped patch embeddings directly to textual features, whereas subsequent refinements including CLIP Surgery~\cite{clipsurgery}, NACLIP~\cite{naclip}, SCLIP~\cite{sclip}, and ClearCLIP~\cite{clearclip} enhanced spatial fidelity via attention restructuring. Intermediate-layer exploitation in ITACLIP~\cite{itaclip} and SC-CLIP~\cite{scclip}, clustering-based regularization in CaR~\cite{car} and LaVG~\cite{lavg}, and diffusion-based generative priors in OVDiff~\cite{ovdiff}, FreeDA~\cite{freeda}, and FOSSIL~\cite{fossil} further uncovered spatial cues in vision-language models. Beyond pure CLIP-based solutions, recent studies incorporate auxiliary vision foundation models to inject structural priors. ProxyCLIP~\cite{proxyclip} and CASS~\cite{cass} utilize DINO~\cite{dino} for spatial correspondence, while DBA-CLIP~\cite{dbaclip}, Trident~\cite{trident}, CorrCLIP~\cite{corrclip}, and TAG~\cite{tag} pool embeddings guided by SAM~\cite{sam} or DINO masks. Recently, SAM3~\cite{sam3} extended promptable segmentation directly to text concepts. However, querying SAM3 prompts in isolation under underwater color distortion causes severe category misidentification, instance redundancy, and pixel assignment conflicts. UOVSAM overcomes these limitations by pairing frozen SAM3 with SigLIP2~\cite{siglip2} to re-evaluate candidate regions across the full vocabulary, resolving both target-level duplicate masks and scene-level pixel conflicts without extra training.

\begin{figure*}[!t]
  \centering
  \includegraphics[width=\textwidth]{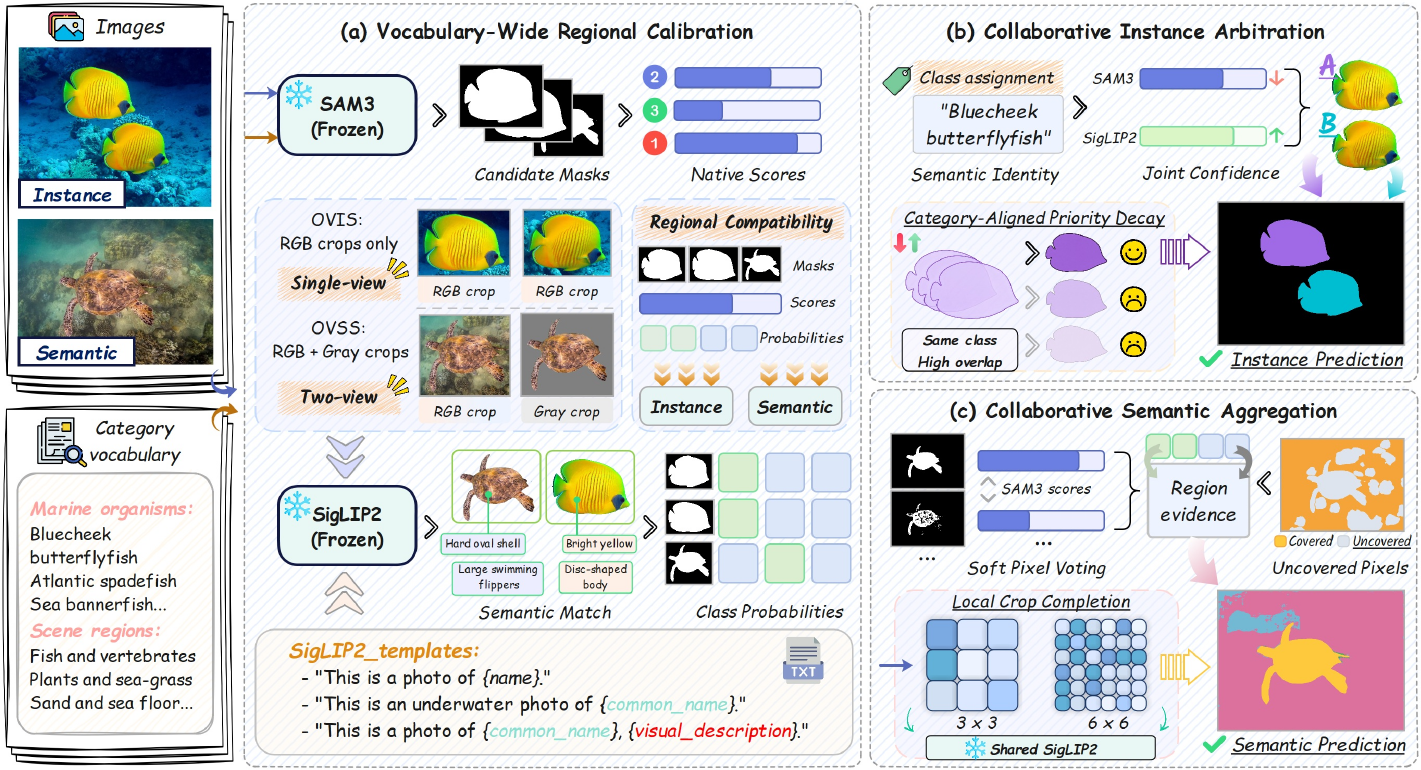}  
    \caption{\textbf{Overview of the training-free UOVSAM framework.} (a) Vocabulary-wide regional semantic alignment: coupling frozen SAM3 proposals with multi-view SigLIP2 category probabilities into unified regional compatibility. (b) Collaborative instance arbitration: joint confidence scoring and category-aligned priority decay for OVIS. (c) Pixel-level semantic evidence aggregation: soft pixel voting with $3\times3$ and $6\times6$ local crop completion for OVSS.}

  \label{fig:method}
\end{figure*}

\section{Method}
\label{sec:method}

We present \textbf{UOVSAM} to unify underwater open-vocabulary instance and semantic segmentation while keeping all weights frozen (\textcolor{mylinkcolor}{Figure~\ref{fig:method}}). Following the task formulation (\textcolor{mylinkcolor}{\S\ref{sec:preliminary}}), we introduce \textit{Vocabulary-Wide Regional Calibration} (\textcolor{mylinkcolor}{\S\ref{sec:alignment}}) to recalibrate SAM3 region proposals with SigLIP2. We then develop \textit{Collaborative Instance Arbitration} (\textcolor{mylinkcolor}{\S\ref{sec:instance}}) and \textit{Collaborative Semantic Aggregation} (\textcolor{mylinkcolor}{\S\ref{sec:semantic}}) to derive consistent instance and semantic predictions.

\subsection{Task Formulation}
\label{sec:preliminary}

The goal of TF-UOVS is to segment an underwater image $I \in \mathbb{R}^{H \times W \times 3}$ over an arbitrary category vocabulary $\mathcal{C} = \{c_1, \dots, c_C\}$ at both the instance and semantic levels without in-domain training. Under this unified setting, OVIS predicts a set of individual object masks paired with corresponding category labels in $\mathcal{C}$, whereas OVSS assigns a unique category label from $\mathcal{C}$ to every pixel in $I$.

\textbf{Bottlenecks.} When directly applied to TF-UOVS, frozen SAM3~\cite{sam3} queries each concept in $\mathcal{C}$ independently to predict candidate region masks $\mathcal{M} = \{m_1, m_2, \dots, m_N\}$ and native confidence scores $\mathcal{G} = \{g_1, g_2, \dots, g_N\}$. Because isolated prompt evaluation lacks cross-category competition across $\mathcal{C}$, underwater color distortion and inter-species similarity easily induce category misidentification and duplicate masks in OVIS alongside pixel ownership conflicts in OVSS.

\subsection{Vocabulary-Wide Regional Calibration}
\label{sec:alignment}

To decouple spatial hypothesis generation from source prompt bias, we re-evaluate each candidate region against the entire category vocabulary $\mathcal{C}$ using the frozen vision-language model SigLIP2~\cite{siglip2}. Prevailing promptable pipelines rely on solitary species names as text anchors, yet a single canonical label is semantically sparse and highly vulnerable to aquatic color distortion. To establish robust semantic anchors, we describe each category $c \in \mathcal{C}$ using $L$ static texts $\{t_{c,k}\}_{k=1}^{L}$ covering its canonical name, common alias, and visual appearance attributes. Denoting the frozen SigLIP2 text encoder as $E_T$ and the $\ell_2$-normalization operator as $\nu(\cdot)$, we construct the unified category embedding via
\begin{equation}
\mathbf{e}_c = \nu\!\left(\frac{1}{L}\sum_{k=1}^{L}\nu\!\left(E_T(t_{c,k})\right)\right), \quad \text{where } \mathbf{e}_c \in \mathbb{R}^{d}
\label{eq:text_embed}
\end{equation}
where normalizing individual text embeddings prior to averaging prevents descriptions with larger vector norms from dominating the representation, while the outer normalization projects all category anchors onto a shared unit hypersphere.

For each candidate region, we crop its expanded bounding box under complementary visual views $v \in \mathcal{V}$ and extract normalized visual representations $\mathbf{f}^{(v)} \in \mathbb{R}^{d}$ via the frozen SigLIP2 image encoder. Here, natural RGB crops preserve local habitat context, whereas gray-masked crops suppress background clutter to highlight internal organism appearance. We first evaluate the positive cross-modal matching potential between visual features and category anchors through a temperature-scaled exponential potential function:
\begin{equation}
\ell^{(v)}(c) = \exp\!\left(\frac{a\langle \mathbf{f}^{(v)}, \mathbf{e}_c \rangle}{T}\right),
\label{eq:sem_likelihood}
\end{equation}
where $a > 0$ denotes the pre-trained logit scale and $T > 0$ is the inference temperature. This potential serves as the semantic likelihood measuring local cross-modal alignment. Averaging the resulting softmax distributions across all visual views then yields the vocabulary-wide probability distribution:
\begin{equation}
p(c) = \frac{1}{|\mathcal{V}|}\sum_{v \in \mathcal{V}}\frac{\ell^{(v)}(c)}{\sum_{c'=1}^{C}\ell^{(v)}(c')},
\label{eq:sem_posterior}
\end{equation}
where $p \in \Delta^{C-1}$ represents the probability simplex over $\mathcal{C}$. Through this formulation, SAM3 and SigLIP2 provide orthogonal regional evidence. Specifically, SAM3's native score reflects geometric objectness by quantifying how strongly a region is supported as a coherent spatial entity, whereas SigLIP2's distribution captures semantic likelihood by measuring relative category compatibility. Coupling these two complementary cues yields a unified regional compatibility vector:
\begin{equation}
\mathcal{J}(c) = g \cdot p(c), \quad \text{where } \sum_{c=1}^{C} \mathcal{J}(c) = g,
\label{eq:joint_compat}
\end{equation}
where $g$ governs the total support mass contributed by the candidate region and $p(c)$ determines how this support mass is directionally allocated across categories.

\noindent\textbf{Challenge.} Nevertheless, recalibrating regional semantics alone is insufficient for unified scene perception. Overlapping proposals triggered by different prompts still cause duplicate instance predictions in OVIS, while prematurely collapsing $\mathcal{J}(c)$ into a single hard label discards secondary category cues needed to resolve pixel conflicts in OVSS.

\definecolor{oursbg}{HTML}{F4F8FC}
\definecolor{oursbgstrong}{HTML}{E3F5FF}

\begin{table*}[t]
\centering
\small
\caption{\textbf{Open-vocabulary instance segmentation on MARIS.}
Baseline rows follow the ConvNeXt-L comparison block.
The SAM3 baseline uses category-name prompts and native labels and scores.
UOVSAM uses frozen SAM3 and SigLIP2 without training on MARIS.
`Extra-Training' indicates additional training on MARIS.
All entries report mask AP (\%); orange arrows indicate percentage-point gains over SAM3.}
\label{tab:ovis}
\setlength{\tabcolsep}{0.1pt}
\renewcommand{\arraystretch}{1.15}

\begin{tabular}{
    r c c<{\hspace{4pt}}!{\vrule width 0.8pt}
    >{\hspace{3pt}}c c c<{\hspace{4pt}}:
    >{\hspace{4pt}}c c c<{\hspace{4pt}}:
    >{\hspace{4pt}}c c c<{\hspace{4pt}}
}
\noalign{\setlength{\arrayrulewidth}{1.2pt}%
  \csname adl@hline\endcsname\relax\arrayrulewidth
  \hrule height\arrayrulewidth}

\rowcolor{lightgray}
& \textbf{Extra-} & & \multicolumn{3}{c}{\textbf{Intersection}}
& \multicolumn{3}{!{\vrule width 0.4pt}c}{\textbf{Open-Vocabulary}}
& \multicolumn{3}{!{\vrule width 0.4pt}c}{\textbf{Overall}} \\
\rowcolor{lightgray}
\multicolumn{1}{c}{\multirow{-2}{*}{\textbf{Method}}}
& \textbf{Training}
& \multicolumn{1}{c<{\hspace{4pt}}!{\vrule width 0.8pt}}{\multirow{-2}{*}{\textbf{Backbone}}}
& mAP$\uparrow$ & AP$_{50}$$\uparrow$ & \multicolumn{1}{c<{\hspace{4pt}}}{AP$_{75}$$\uparrow$}
& \multicolumn{1}{!{\vrule width 0.4pt}>{\hspace{4pt}}c}{mAP$\uparrow$} & AP$_{50}$$\uparrow$ & \multicolumn{1}{c<{\hspace{4pt}}}{AP$_{75}$$\uparrow$}
& \multicolumn{1}{!{\vrule width 0.4pt}>{\hspace{4pt}}c}{mAP$\uparrow$} & AP$_{50}$$\uparrow$ & AP$_{75}$$\uparrow$ \\
\hline\hline
\rowcolor{white}
\multicolumn{12}{l}{\textcolor{gray!60}{\textit{{In-domain open-vocabulary instance segmentation}}}} \\
\rowcolor{white}
OVSeg~\pub{CVPR23} & \ding{51} & ViT-L & 48.96 & 57.92 & 53.64 & 44.63 & 51.89 & 48.25 & 46.41 & 54.23 & 50.36 \\
\rowcolor{gray!10}
ODISE~\pub{CVPR23} & \ding{51} & ViT-L & 49.32 & 58.75 & 54.26 & 45.18 & 52.64 & 48.93 & 46.95 & 55.02 & 51.07 \\
\rowcolor{white}
SAN~\pub{CVPR23} & \ding{51} & ViT-L & 50.17 & 59.63 & 55.08 & 46.05 & 53.47 & 49.76 & 47.78 & 55.86 & 51.92 \\
\rowcolor{gray!10}
FCCLIP~\pub{NeurIPS23} & \ding{51} & ConvNeXt-L & 54.29 & 63.33 & 58.37 & 50.99 & 58.66 & 54.57 & 52.17 & 60.33 & 55.92 \\
\rowcolor{white}
MAFT+~\pub{ECCV24} & \ding{51} & ConvNeXt-L & 55.32 & 64.24 & 59.42 & 51.54 & 59.44 & 55.74 & 53.41 & 61.36 & 58.88 \\
\rowcolor{gray!10}
EOVSeg~\pub{AAAI25} & \ding{51} & ConvNeXt-L & 51.72 & 63.16 & 55.57 & 48.32 & 57.26 & 51.53 & 49.53 & 59.36 & 53.04 \\
\rowcolor{white}
MARIS~\pub{CVPR2026} & \ding{51} & ConvNeXt-L & 61.55 & 71.02 & 66.04 & 54.02 & 61.54 & 57.44 & 56.71 & 64.92 & 60.51 \\

\hline
\rowcolor{white}
\multicolumn{12}{l}{\textcolor{gray!60}{\textit{{Training-free open-vocabulary instance segmentation}}}} \\

\rowcolor{white}
SAM3~\pub{ICLR2026} & \ding{55} & SAM3 & 32.23 & 36.08 & 35.13 & 22.90 & 26.53 & 25.08 & 26.23 & 29.94 & 28.66 \\

\hdashline
\rowcolor{oursbgstrong}
\multicolumn{1}{c}{\rule[-1.1ex]{0pt}{3.8ex}\textbf{UOVSAM (Ours)}} & \ding{55} & SAM3 + SigLIP2 & \textbf{71.06}{\tiny\color{RedOrange}$\uparrow$9.5} & \textbf{79.35}{\tiny\color{RedOrange}$\uparrow$8.3} & \textbf{77.43}{\tiny\color{RedOrange}$\uparrow$11.4} & \textbf{69.48}{\tiny\color{RedOrange}$\uparrow$15.5} & \textbf{77.46}{\tiny\color{RedOrange}$\uparrow$15.9} & \textbf{74.80}{\tiny\color{RedOrange}$\uparrow$17.4} & \textbf{70.04}{\tiny\color{RedOrange}$\uparrow$13.3} & \textbf{78.13}{\tiny\color{RedOrange}$\uparrow$13.2} & \textbf{75.74}{\tiny\color{RedOrange}$\uparrow$15.2} \\
\noalign{\setlength{\arrayrulewidth}{1.2pt}%
  \csname adl@hline\endcsname\relax\arrayrulewidth
  \hrule height\arrayrulewidth}
\end{tabular}

\end{table*}


\subsection{Collaborative Instance Arbitration}
\label{sec:instance}

To resolve instance-level redundancy in OVIS, we retain the top-$K_0$ candidate regions $\mathcal{I}$ ranked by $g$ and reassign each proposal to its optimal category $\hat{c} = \arg\max_{c \in \mathcal{C}} p(c)$ with peak semantic probability $u = p(\hat{c})$. Rather than treating category recognition and duplicate removal as isolated steps, we leverage the recalibrated semantics to govern inter-region competition and sequential priority ordering.

\noindent\textbf{Category-Aligned Priority Decay.} Notably, vocabulary-wide regional calibration reshapes the relational topology among spatially overlapping proposals. Standard class-aware suppression only penalizes overlapping masks that share identical source prompts, leaving cross-prompt duplicates on the same marine organism unpenalized. By updating category identities to $\hat{c}$ prior to suppression, we establish a category-aligned redundancy indicator between binary masks $B_i$ and $B_j$ as
\begin{equation}
\Gamma_{ij} = \mathbb{I}(\hat{c}_i = \hat{c}_j) \cdot \mathbb{I}(\mathrm{IoU}(B_i, B_j) \ge \tau),
\label{eq:overlap_graph}
\end{equation}
where $\mathbb{I}(\cdot)$ is the indicator function and $\tau$ denotes the overlap threshold. Replacing source prompt labels with recalibrated categories $\hat{c}$ groups duplicate hypotheses triggered by disparate prompts on the same biological entity into a unified competitive equivalence class. During greedy sequential arbitration~\cite{bodla2017softnms}, whenever a higher-priority proposal $j$ is accepted, the score of each remaining candidate $i$ is attenuated by a factor of  $\rho \in (0, 1)$, systematically suppressing redundant explanations while preserving nearby distinct organisms.

\noindent\textbf{Regional Joint Scoring.} Establishing a reliable arbitration order across competing proposals requires jointly evaluating spatial completeness and semantic certainty. Relying solely on the semantic peak $u$ tends to favor fragmentary masks that match localized object textures, whereas relying exclusively on the native response $g$ retains prominent spatial hypotheses with ambiguous category alignment. We therefore formulate the baseline priority score of each candidate using its peak regional compatibility score:
\begin{equation}
s = \mathcal{J}(\hat{c}) = g \cdot u, \quad \text{where } u = p(\hat{c}).
\label{eq:init_score}
\end{equation}
In logarithmic space, this multiplicative formulation additively integrates geometric objectness and semantic likelihood, against which conflicting overlaps incur cumulative decay penalties. While multiplying by $g$ preserves the internal category assignment $\hat{c}$ of each region, it recalibrates the relative priority across distinct proposals so that dominant predictions exhibit both intact object contours and high semantic confidence.

\subsection{Collaborative Semantic Aggregation}
\label{sec:semantic}

To synthesize localized proposals into a dense semantic map for OVSS, prematurely collapsing overlapping regions into hard labels discards valuable secondary category cues. We therefore preserve the full compatibility vector $\mathcal{J}(c)$ across all filtered voting regions $\mathcal{K}$ and defer hard category assignment until pixel-level aggregation.

\noindent\textbf{Regional Evidence Fusion.} At each pixel $x$, we weight the regional compatibility vectors by the thresholded soft mask support $\tilde{m}(x)$ and normalize by the total pixel support to form the regional consensus distribution:
\begin{equation}
R_0(c \mid x) = \frac{1}{W(x)}\sum_{i \in \mathcal{K}} \tilde{m}_i(x)\mathcal{J}_i(c),
\label{eq:region_consensus}
\end{equation}
where $W(x)$ denotes the total support mass accumulated across all voting regions at pixel $x$. On the probability simplex, $R_0(c \mid x)$ corresponds to the exact forward Kullback-Leibler (KL) barycenter of the participating regional distributions~\cite{nielsen2009centroids}. Unlike rigid max-pooling that relies solely on a single dominant proposal, this mean-seeking mixture allows consistent secondary probabilities across overlapping regions to reinforce each other and form a robust collective consensus.

\noindent\textbf{Local Crop Completion.} Because candidate masks do not necessarily cover the entire underwater scene, background pixels whose total support $W(x)$ falls below a numerical threshold $\eta > 0$ lack reliable regional evidence. To prevent arbitrary tie-breaking on uncovered areas, we aggregate predictions from multi-scale local image crops matched against the shared category anchors $\{\mathbf{e}_c\}_{c=1}^{C}$ into a spatially weighted distribution $G(c \mid x)$, completing the regional probability map via
\begin{equation}
R(c \mid x) =
\begin{cases}
R_0(c \mid x), & W(x) > \eta, \\
G(c \mid x), & W(x) \le \eta.
\end{cases}
\label{eq:local_completion}
\end{equation}

\noindent\textbf{Contextual Evidence Fusion.} While region-centric aggregation captures holistic object appearance, assigning a uniform distribution $p(c)$ across a mask's spatial support can smooth out subtle intra-region variations along complex boundaries. Conversely, SAM3's native pixel-level response $D(c \mid x)$ preserves fine-grained positional variations conditioned on each query. Applying a small probability floor for numerical stability yields regularized distributions $\bar{R}(c \mid x)$ and $\bar{D}(c \mid x)$, which we fuse using a fixed balancing weight $\lambda \in [0, 1]$ via logarithmic pooling:
\begin{equation}
Q(c \mid x) \propto \bar{R}(c \mid x)^{1-\lambda} \cdot \bar{D}(c \mid x)^{\lambda}.
\label{eq:log_pooling}
\end{equation}
From a variational perspective, whereas \textcolor{mylinkcolor}{Eq.~\ref{eq:local_completion}} minimizes forward KL divergence to inclusively preserve multi-region hypotheses, \textcolor{mylinkcolor}{Eq.~\ref{eq:log_pooling}} minimizes the reverse KL divergence $(1-\lambda)\mathrm{KL}(\mathbf{z} \parallel \bar{R}) + \lambda\mathrm{KL}(\mathbf{z} \parallel \bar{D})$~\cite{genest1986pooling}. This mode-seeking formulation sharpens consensus categories supported jointly by regional semantics and local pixel context, and applying the argmax operation over $Q(c \mid x)$ yields the final semantic segmentation output.

\definecolor{oursbg}{HTML}{F4F8FC}
\definecolor{oursbgstrong}{HTML}{E3F5FF}

\begin{table*}[t]
\centering
\small
\caption{\textbf{Open-vocabulary semantic segmentation on UOVSBench.}
Baseline values follow the ViT-H/14 block.
`Extra-Training' indicates additional training on the target datasets.
mIoU values are percentages; Avg. denotes the mean across six datasets.
Bold entries show UOVSAM; orange arrows indicate percentage-point gains over the SAM3 baseline.}
\label{tab:ovss1}
\setlength{\tabcolsep}{2.6pt}
\renewcommand{\arraystretch}{1.15}

\begin{tabular}{
    r c c<{\hspace{4pt}}!{\vrule width 0.8pt}
    c:
    c:
    c:
    c:
    c:
    c:
    c
}
\noalign{\setlength{\arrayrulewidth}{1.2pt}%
  \csname adl@hline\endcsname\relax\arrayrulewidth
  \hrule height\arrayrulewidth}

\rowcolor{lightgray}
& \textbf{Extra-} & & \multicolumn{6}{c!{\vrule width 0.4pt}}{\textbf{UOVSBench}} & \textbf{Avg.}$\uparrow$ \\
\rowcolor{lightgray}
\multicolumn{1}{c}{\multirow{-2}{*}{\textbf{Method}}}
& \textbf{Training}
& \multicolumn{1}{c<{\hspace{4pt}}!{\vrule width 0.8pt}}{\multirow{-2}{*}{\textbf{Backbone}}}
& \multicolumn{1}{c}{DUT-USEG}
& \multicolumn{1}{c}{MAS3K}
& \multicolumn{1}{c}{SUIM}
& \multicolumn{1}{c}{USIS10K}
& \multicolumn{1}{c}{USIS16K}
& \multicolumn{1}{c!{\vrule width 0.4pt}}{AquaOV255}
& mIoU \\
\hline\hline
\rowcolor{white}
\multicolumn{10}{l}{\textcolor{gray!60}{\textit{{CLIP-based training-free semantic segmentation}}}} \\
\rowcolor{white}
ClearCLIP~\pub{ECCV2024} & \ding{55} & ViT-H/14 & 13.23 & 39.26 & 28.41 & 22.80 & 36.08 & 26.42 & 27.70 \\
\rowcolor{gray!10}
SCLIP~\pub{ECCV2024} & \ding{55} & ViT-H/14 & 30.80 & 26.14 & 34.43 & 33.03 & 25.32 & 16.58 & 27.72 \\
\rowcolor{white}
ProxyCLIP~\pub{ECCV2024} & \ding{55} & ViT-H/14 & 31.29 & 37.91 & 52.34 & 41.26 & 37.89 & 26.41 & 37.85 \\
\rowcolor{gray!10}
Trident~\pub{ICCV2025} & \ding{55} & ViT-H/14 & 27.15 & 40.43 & 52.83 & 40.96 & 42.43 & 30.17 & 39.00 \\
\rowcolor{white}
CorrCLIP~\pub{ICCV2025} & \ding{55} & ViT-H/14 & 36.10 & 40.34 & 54.34 & 44.88 & 42.35 & 29.57 & 41.26 \\
\rowcolor{gray!10}
Earth2Ocean~\pub{CVPR2026} & \ding{55} & ViT-H/14 & 55.24 & 47.15 & 61.04 & 49.12 & 45.68 & 39.76 & 49.67 \\
\hline
\rowcolor{white}
\multicolumn{10}{l}{\textcolor{gray!60}{\textit{{Promptable training-free semantic segmentation}}}} \\
\rowcolor{white}
SAM3~\pub{ICLR2026} & \ding{55} & SAM3 & 20.55 & 19.14 & 33.77 & 28.23 & 16.56 & 7.99 & 21.04 \\
\hdashline
\rowcolor{oursbgstrong}
\multicolumn{1}{c}{\rule[-1.1ex]{0pt}{3.8ex}\textbf{UOVSAM (Ours)}} & \ding{55} & SAM3 + SigLIP2 & \textbf{64.68}{\tiny\color{RedOrange}$\uparrow$9.4} & \textbf{56.64}{\tiny\color{RedOrange}$\uparrow$9.5} & \textbf{67.89}{\tiny\color{RedOrange}$\uparrow$6.8} & \textbf{50.48}{\tiny\color{RedOrange}$\uparrow$1.4} & \textbf{77.01}{\tiny\color{RedOrange}$\uparrow$31.3} & \textbf{73.80}{\tiny\color{RedOrange}$\uparrow$34.0} & \textbf{65.08}{\tiny\color{RedOrange}$\uparrow$15.4} \\
\noalign{\setlength{\arrayrulewidth}{1.2pt}%
  \csname adl@hline\endcsname\relax\arrayrulewidth
  \hrule height\arrayrulewidth}
\end{tabular}
\end{table*}


\section{Experiments}
\subsection{Experimental Settings}

\noindent\textbf{1) Datasets.}
We evaluate \textbf{UOVSAM} on both \textit{OVIS} and \textit{OVSS} benchmarks. For OVIS, we use the MARIS validation set~\cite{maris} (10,439 images across 115 categories) and follow its official partition of 41 Intersection, 74 Open-Vocabulary, and 115 Overall classes. While this split reflects overlap with MARIS training categories, our framework remains strictly training-free across all groups. For OVSS, we adopt UOVSBench~\cite{uovsbench}, comprising five adapted underwater datasets (DUT-USEG, MAS3K, SUIM, USIS10K, and USIS16K) alongside its newly introduced AquaOV255 benchmark (20,722 samples across 254 categories).

\noindent\textbf{2) Evaluation Metrics.}
For OVIS, we report mask Average Precision (AP), $\text{AP}_{50}$, and $\text{AP}_{75}$. For OVSS, we report mean IoU (mIoU), mean class accuracy (mAcc), and overall pixel accuracy (aAcc) in percentages, weighted equally across all six datasets.

\noindent\textbf{3) Implementation Details.}
Our work builds upon the official pretrained SAM3~\cite{sam3} for text-conditioned mask generation and SigLIP2 SO400M/14~\cite{siglip2} for vocabulary-wide regional calibration with all model parameters frozen. As for text input, we use fixed dataset-level concept prompts and encode category semantics through a three-template ensemble combining scientific names, common names, and visual descriptions. During inference, we retain at most 100 regional candidates from an initial pool of 300 proposals per image. Our implementation is based on \texttt{PyTorch}, and all experiments are conducted on two NVIDIA A800 GPUs. More implementation details are provided in Supplementary \textcolor{mylinkcolor}{Appendix.~\ref{sec:supp_settings}}.

\subsection{Comparison with State-of-the-Art}
\label{sec:comparison}

\noindent\textbf{1) Overall Comparison.}
We evaluate \textbf{UOVSAM} across two primary comparative settings, including \ding{172} benchmarking against in-domain open-vocabulary instance segmentation methods on MARIS~\cite{maris}, and \ding{173} comparing with CLIP-based training-free semantic segmentation methods on UOVSBench~\cite{uovsbench}. Under both settings, we also evaluate a native frozen SAM3 baseline. Details of the compared methods and baseline configurations appear in \textcolor{mylinkcolor}{Appendix.~\ref{sec:supp_compared_methods}}.

\noindent\textbf{2) Underwater Open-Vocabulary Instance Segmentation.}%
\label{sec:ovis_results}\enspace%
\textcolor{mylinkcolor}{Table~\ref{tab:ovis}} reports the quantitative comparison of \textbf{UOVSAM} against existing in-domain supervised and training-free OVIS approaches. In particular, on the 74 unseen Open-Vocabulary categories, \textbf{UOVSAM} achieves the best performance across all metrics and surpasses the recent top-leading method MARIS by a remarkable margin of \textbf{15.46\%} mAP (\textbf{+46.58\%} over frozen SAM3). Even without any in-domain training, our framework still outperforms all supervised competitors on the 41 Intersection categories directly seen during their training pipelines, elevating Overall mAP to \textbf{70.04\%}. These compelling results demonstrate that coupling SAM3's precise spatial proposals with SigLIP2's vocabulary-wide regional calibration and same-class score decay effectively resolves target-level semantic ambiguity without sacrificing boundary accuracy.

\noindent\textbf{3) Underwater Open-Vocabulary Semantic Segmentation.}%
\label{sec:ovss_results}\enspace%
\textcolor{mylinkcolor}{Table~\ref{tab:ovss1}} reports the quantitative comparison of \textbf{UOVSAM} against existing training-free OVSS approaches across all six UOVSBench benchmarks. In particular, \textbf{UOVSAM} achieves the best performance on every dataset with \textbf{65.08\%} average mIoU, and exhibits exceptional superiority on the challenging large-vocabulary AquaOV255 benchmark by reaching \textbf{73.80\%} mIoU with a remarkable gain of \textbf{34.04\%}. Crucially, this is accomplished using only \textit{fixed offline category prompts} without invoking any multimodal large language model (MLLM) for per-image labeling during inference. These results confirm that projecting calibrated regional probability distributions into dense pixel-level semantic evidence effectively resolves scene-wide pixel conflicts and spatial ambiguity across large taxonomic vocabularies.

\begin{figure}[!t]
  \centering
  \includegraphics[width=\columnwidth]{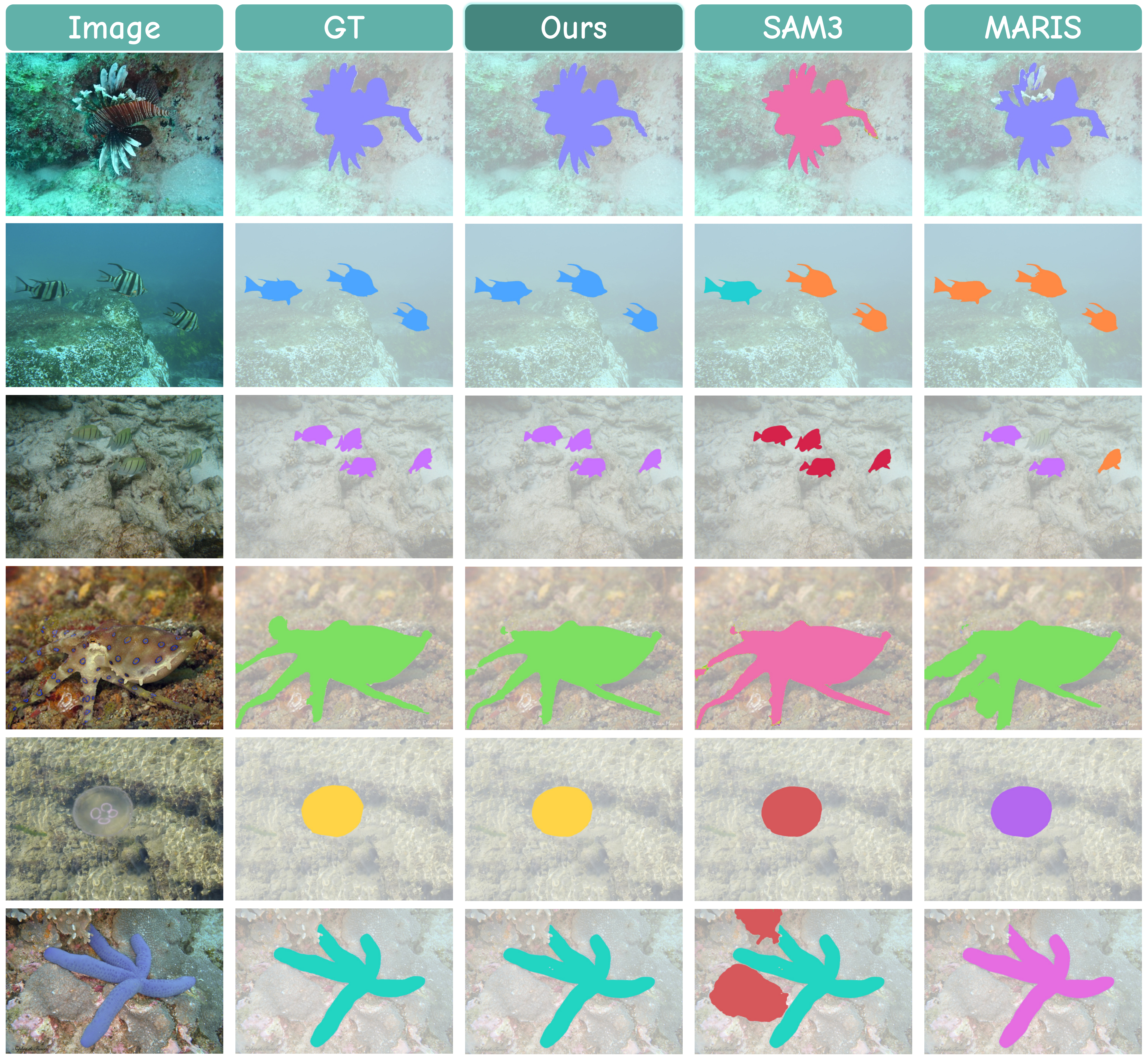}  
    \caption{\textbf{Qualitative comparison} results for OVIS on MARIS. }

  \label{fig:keshihua}
\end{figure}



\noindent\textbf{4) Qualitative results for OVIS.}
\textcolor{mylinkcolor}{Figure~\ref{fig:keshihua}} compares UOVSAM with SAM3 and MARIS.
SAM3 captures object contours but assigns incorrect categories to several targets and produces spurious detections around the starfish.
MARIS also exhibits misclassification, missed instances, and incomplete masks, particularly for the fish groups and octopus.

\begin{figure}[!t]
  \centering
  \includegraphics[width=\columnwidth]{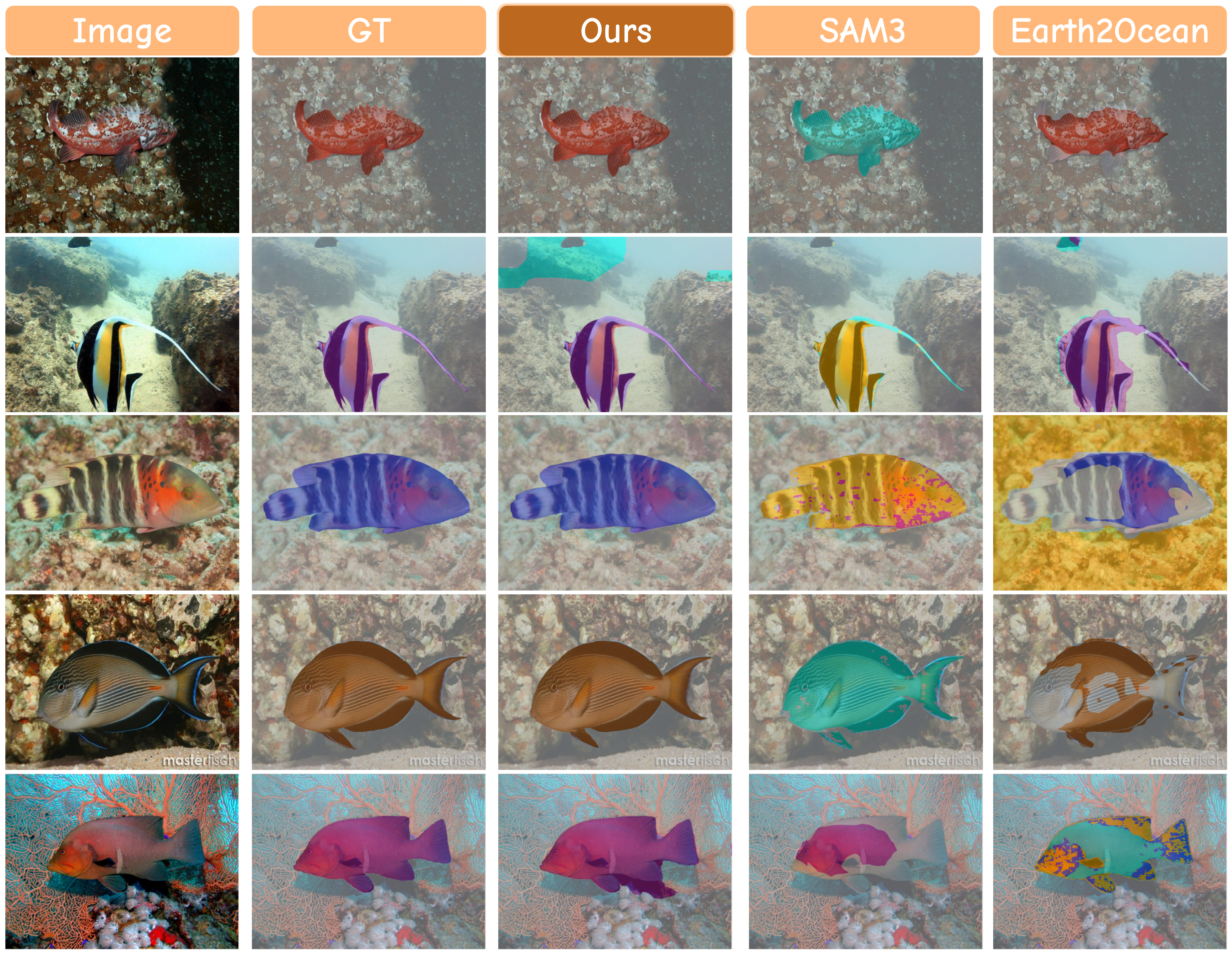}  
    \caption{\textbf{Qualitative comparison} results for OVSS on UOVSBench. }

  \label{fig:keshihua2}
  \vspace{-5pt}
\end{figure}

\noindent\textbf{5) Qualitative results for OVSS.}
\textcolor{mylinkcolor}{Figure~\ref{fig:keshihua2}} compares UOVSAM with SAM3 and Earth2Ocean on UOVSBench.
SAM3 localizes fish regions but assigns incorrect categories and produces inconsistent labels within individual objects.
Earth2Ocean also exhibits fragmented predictions and incomplete object coverage, particularly in the last two examples.
UOVSAM produces more coherent semantic regions with more accurate category assignments and closer agreement with the ground truth. Further qualitative comparisons for instance and semantic segmentation appear in \textcolor{mylinkcolor}{Appendix.~\ref{sec:supp_qualitative}}.

\begingroup
\captionsetup[table]{skip=4pt,hypcap=false}
\begin{table*}[!t]
  \centering
  \begin{minipage}[t]{\columnwidth}
    \footnotesize
\caption{\textbf{OVIS component ablations on MARIS.}
Mask AP (\%) on 74 unseen classes and all 115 classes (\textit{Avg.}) with fixed SAM3 proposals.
$\Delta$ denotes unseen mAP gain over SAM3 + SigLIP2.}
\label{tab:uovsam_ovis_method_ablation}
\centering
\renewcommand{\arraystretch}{1.15}
\setlength{\tabcolsep}{2pt}
\begin{tabularx}{\columnwidth}{l!{\vrule width 0.8pt}YYY!{\vrule width 0.4pt}Yc}
\noalign{\hrule height 1.2pt}
\rowcolor{lightgray}
\multicolumn{1}{c!{\vrule width 0.8pt}}{Methods} & mAP$\uparrow$ & AP$_{50}\uparrow$ & AP$_{75}\uparrow$ & \textbf{Avg.}$\uparrow$ & $\Delta$ \\
\hline\hline
SAM3 & 21.61 & 24.61 & 23.29 & 25.28 & $-$ \\
$+$ \textbf{\textit{SigLIP2}} & 35.67 & 39.57 & 37.99 & 36.32 & $-$ \\
\hdashline
$+$ \textbf{\textit{Regional Cali.}}~\Section\ref{sec:alignment} & 39.85 & 43.98 & 42.46 & 40.33 & \textcolor{ablationgain}{$+4.18$} \\
$+$ \textbf{\textit{Priority Dec.}}~\Section\ref{sec:instance} & 66.91 & 74.23 & 71.78 & 66.53 & \textcolor{ablationgain}{$+31.24$} \\
$+$ \textbf{\textit{Joint Scor.}}~\Section\ref{sec:instance} & \textbf{69.48} & \textbf{77.46} & \textbf{74.80} & \textbf{70.04} & \textcolor{ablationgain}{$+33.81$} \\
\noalign{\hrule height 1.2pt}
\end{tabularx}

  \end{minipage}\hfill
  \begin{minipage}[t]{\columnwidth}
    \footnotesize
\caption{\textbf{OVSS component ablations on UOVSBench.}
mIoU (\%) on three subsets and their mean (\textit{Avg.}) with fixed SAM3 proposals. $\Delta$ is the mean gain over SAM3 + SigLIP2.}
\label{tab:uovsam_ovss_method_ablation}
\centering
\renewcommand{\arraystretch}{1.15}
\setlength{\tabcolsep}{1.5pt}
\begin{tabularx}{\columnwidth}{l!{\vrule width 0.8pt}ccc!{\vrule width 0.4pt}Yc}
\noalign{\hrule height 1.2pt}
\rowcolor{lightgray}
\multicolumn{1}{c!{\vrule width 0.8pt}}{Methods} & MAS3K & USIS16K & AquaOV255 & \textbf{Avg.}$\uparrow$ & $\Delta$ \\
\hline\hline
SAM3 & 22.53 & 17.38 & 9.40 & 16.44 & $-$ \\
$+$ \textbf{\textit{SigLIP2}} & 46.24 & 62.64 & 53.54 & 54.14 & $-$ \\
\hdashline
$+$ \textbf{\textit{Regional Cali.}}~\Section\ref{sec:alignment} & 49.18 & 70.50 & 68.75 & 62.81 & \textcolor{ablationgain}{$+8.67$} \\
$+$ \textbf{\textit{Regional Fus.}}~\Section\ref{sec:semantic} & 49.36 & 70.95 & 69.29 & 63.20 & \textcolor{ablationgain}{$+9.06$} \\
$+$ \textbf{\textit{Crop Comp.}}~\Section\ref{sec:semantic} & \textbf{56.64} & \textbf{77.01} & \textbf{73.80} & \textbf{69.15} & \textcolor{ablationgain}{$+15.01$} \\
\noalign{\hrule height 1.2pt}
\end{tabularx}

  \end{minipage}
\end{table*}
\endgroup

\vspace{-7pt}

\subsection{Ablation study}
\label{sec:ablation}

\noindent\textbf{Key Component Analysis on OVIS.}
\textcolor{mylinkcolor}{Table~\ref{tab:uovsam_ovis_method_ablation}} progressively evaluates our OVIS components on fixed SAM3 proposals.
Naive SigLIP2 relabeling ($2^{\text{nd}}$ row) alleviates isolated-prompt bias, yet remains constrained by sparse text anchors and severe cross-prompt mask duplication.
As shown in the $3^{\text{rd}}$--$5^{\text{th}}$ rows, our modules operate collaboratively: regional calibration strengthens taxonomic alignment, category-aligned priority decay suppresses duplicate hypotheses to deliver a decisive gain of \textbf{31.24\%}, and joint scoring further lifts unseen mAP to \textbf{69.48\%} with a cumulative gain of \textbf{33.81\%}.
These results confirm that decoupling duplicate suppression from source prompts and harmonizing geometric objectness with semantic certainty are essential for accurate instance arbitration.

\noindent\textbf{Key Component Analysis on OVSS.}
\textcolor{mylinkcolor}{Table~\ref{tab:uovsam_ovss_method_ablation}} ablates our OVSS components under pure regional inference ($\lambda=0$).
While naive SigLIP2 ($2^{\text{nd}}$ row) notably outperforms standalone SAM3, it still suffers from coarse category matching and noisy fallback predictions outside candidate mask coverage.
Across the $3^{\text{rd}}$--$5^{\text{th}}$ rows, regional calibration yields an average mIoU gain of \textbf{8.67\%}, soft evidence fusion reinforces multi-region consensus, and local crop completion resolves uncovered pixels to reach \textbf{69.15\%} mean mIoU with an overall gain of \textbf{15.01\%}.
This progression validates that retaining soft vocabulary-wide distributions and supplementing sparse proposal coverage with multi-scale local semantics effectively resolve pixel-level ambiguity across diverse taxonomic scales.

\begin{figure}[!t]
  \centering
  \includegraphics[width=.96\linewidth]{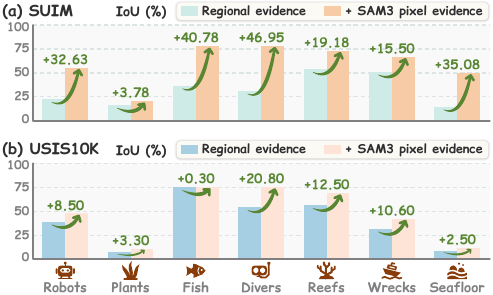}
\caption{\textbf{Effect of SAM3 pixel evidence on per-class IoU.}
Contextual fusion consistently outperforms regional evidence across all classes on (a) SUIM and (b) USIS10K.}
  \label{fig:ovss_class_iou}
  \vspace{-5pt}
\end{figure}

\noindent\textbf{Effect of SAM3 Pixel Evidence.}
\textcolor{mylinkcolor}{Figure~\ref{fig:ovss_class_iou}} evaluates fusing native SAM3 pixel evidence ($\lambda=0.5$) on SUIM and USIS10K.
Integrating contextual pixel responses brings consistent IoU improvements across every category on both benchmarks, achieving gains of up to \textbf{46.95\%} on \textit{Divers} in SUIM and \textbf{20.80\%} in USIS10K.
Substantial improvements also emerge on structurally complex background categories such as \textit{Seafloor} and \textit{Reefs}, where holistic mask proposals alone often leave coarse boundaries.
This confirms that mode-seeking pixel fusion effectively sharpens local object and benthic transitions that uniform regional distributions tend to oversmooth.
More ablations and prompt analyses are provided in \textcolor{mylinkcolor}{Appendix~\ref{sec:supp_quantitative}}.

\section{Conclusion}
\label{sec:conclusion}

In this paper, we presented \textbf{UOVSAM}, a unified training-free framework that synergizes SAM3 and SigLIP2 for underwater open-vocabulary instance and semantic segmentation. 
To overcome the category misidentification, mask redundancy, and pixel assignment conflicts caused by isolated prompt evaluation, UOVSAM introduces \textit{Vocabulary-Wide Regional Calibration} to couple geometric objectness with full-vocabulary semantic likelihood, followed by \textit{Collaborative Instance Arbitration} and \textit{Collaborative Semantic Aggregation} for consistent target and pixel predictions. 
Extensive experiments on MARIS and UOVSBench confirm that UOVSAM achieves state-of-the-art training-free performance across both tasks. 
Future work will explore extending this training-free paradigm to underwater video segmentation and real-time marine deployment.

\section*{LLM Usage Statement}

ChatGPT (OpenAI) was used to assist with language editing and grammar refinement of portions of this manuscript. The authors reviewed and revised all AI-assisted content and take full responsibility for the final manuscript.

{
    \small
    \bibliographystyle{ieeenat_fullname}
    \bibliography{main}

@String(CVPR= {IEEE Conf. Comput. Vis. Pattern Recog.})

@String(ICCV= {Int. Conf. Comput. Vis.})

@String(ECCV= {Eur. Conf. Comput. Vis.})

@String(ICLR = {Int. Conf. Learn. Represent.})

@String(AAAI = {AAAI})

@String(CVPR  = {CVPR})

@String(ICCV  = {ICCV})

@String(ECCV  = {ECCV})

@String(ICLR  = {ICLR})

@article{yi2024camrcnn,
  title   = {Coordinate-Aware {Mask R-CNN} with Group Normalization:
             A underwater marine animal instance segmentation framework},
  author  = {Yi, Dewei and Ahmedov, Hasan Bayarov and Jiang, Shouyong
             and Li, Yiren and Flinn, Sean Joseph and Fernandes, Paul G.},
  journal = {Neurocomputing},
  year    = {2024},
  doi     = {10.1016/j.neucom.2024.127488}
}

@article{ge2025dinet,
  title   = {Underwater image segmentation via the progressive network
             of dual iterative complement enhancement},
  author  = {Ge, Huilin and Ouyang, Jiali},
  journal = {Expert Systems with Applications},
  year    = {2025},
  doi     = {10.1016/j.eswa.2024.126049}
}

@inproceedings{suim,
  title     = {Semantic Segmentation of Underwater Imagery: Dataset and Benchmark},
  author    = {Islam, Md Jahidul and Edge, Chelsey and Xiao, Yuyang
               and Luo, Peigen and Mehtaz, Muntaqim and Morse, Christopher
               and Enan, Sadman Sakib and Sattar, Junaed},
  booktitle = {IROS},
  year      = {2020},
  doi       = {10.1109/IROS45743.2020.9340821}
}

@article{udd,
  title = {{A New Dataset, Poisson GAN and AquaNet for Underwater Object Grabbing}},
  author = {Liu, Chongwei and Wang, Zhihui and Wang, Shijie and Tang, Tao and Tao, Yulong and Yang, Caifei and Li, Haojie and Liu, Xing and Fan, Xin},
  journal = {IEEE Transactions on Circuits and Systems for Video Technology},
  year = {2022},
  doi = {10.1109/tcsvt.2021.3100059},
  url = {https://doi.org/10.1109/tcsvt.2021.3100059}
}

@inproceedings{mas3k,
  title = {{MAS3K: An Open Dataset for Marine Animal Segmentation}},
  author = {Li, Lin and Rigall, Eric and Dong, Junyu and Chen, Geng},
  booktitle = {Bench},
  year = {2021},
  doi = {10.1007/978-3-030-71058-3_12},
  url = {https://doi.org/10.1007/978-3-030-71058-3_12}
}

@article{dutuseg,
  title = {{An Underwater Image Semantic Segmentation Method Focusing on Boundaries and a Real Underwater Scene Semantic Segmentation Dataset}},
  author = {Ma, Zhiwei and Li, Haojie and Wang, Zhihui and Yu, Dan and Wang, Tianyi and Gu, Yingshuang and Fan, Xin and Luo, Zhongxuan},
  journal = {arXiv preprint arXiv:2108.11727},
  year = {2021},
  url = {https://arxiv.org/abs/2108.11727}
}

@article{uiebd,
  title = {{An Underwater Image Enhancement Benchmark Dataset and Beyond}},
  author = {Li, Chongyi and Guo, Chunle and Ren, Wenqi and Cong, Runmin and Hou, Junhui and Kwong, Sam and Tao, Dacheng},
  journal = {IEEE Transactions on Image Processing},
  year = {2020},
  doi = {10.1109/tip.2019.2955241},
  url = {https://doi.org/10.1109/tip.2019.2955241}
}

@article{uiis10k,
  title = {{Advancing Marine Research: UWSAM Framework and UIIS10K Dataset for Precise Underwater Instance Segmentation}},
  author = {Li, Hua and Lian, Shijie and Li, Zhiyuan and Cong, Runmin and Li, Chongyi and Yang, Laurence T. and Zhang, Weidong and Kwong, Sam},
  journal = {arXiv preprint arXiv:2505.15581},
  year = {2025},
  url = {https://arxiv.org/abs/2505.15581}
}

@inproceedings{usis10k,
  title     = {Diving into Underwater: Segment Anything Model Guided
               Underwater Salient Instance Segmentation and A Large-scale Dataset},
  author    = {Lian, Shijie and Zhang, Ziyi and Li, Hua and Li, Wenjie
               and Yang, Laurence Tianruo and Kwong, Sam and Cong, Runmin},
  booktitle = {ICML},
  series    = {Proceedings of Machine Learning Research},
  year      = {2024},
  url       = {https://proceedings.mlr.press/v235/lian24c.html}
}

@article{seaclear,
  title = {{A Dataset for Detection and Segmentation of Underwater Marine Debris in Shallow Waters}},
  author = {{\DJ}ura{\v{s}}, Antun and Wolf, Ben J. and Ilioudi, Athina and Palunko, Ivana and De Schutter, Bart},
  journal = {Scientific Data},
  year = {2024},
  doi = {10.1038/s41597-024-03759-2},
  url = {https://doi.org/10.1038/s41597-024-03759-2}
}

@article{usis16k,
  title = {{USIS16K: High-Quality Dataset for Underwater Salient Instance Segmentation}},
  author = {Hong, Lin and Wang, Xin and Li, Yihao and Wang, Xia},
  journal = {arXiv preprint arXiv:2506.19472},
  year = {2025},
  url = {https://arxiv.org/abs/2506.19472}
}

@inproceedings{maris,
  title     = {{MARIS}: Marine Open-Vocabulary Instance Segmentation},
  author    = {Li, Bingyu and Wang, Feiyu and Zhang, Da
               and Zhao, Zhiyuan and Gao, Junyu and Li, Xuelong},
  booktitle = {CVPR},
  year      = {2026},
  url       = {https://openaccess.thecvf.com/content/CVPR2026/html/Li_MARIS_Marine_Open-Vocabulary_Instance_Segmentation_CVPR_2026_paper.html}
}

@inproceedings{uovsbench,
  title     = {Exploring the Underwater World Segmentation without Extra Training},
  author    = {Li, Bingyu and Huo, Tao and Zhang, Da
               and Zhao, Zhiyuan and Gao, Junyu and Li, Xuelong},
  booktitle = {CVPR},
  year      = {2026},
  url       = {https://openaccess.thecvf.com/content/CVPR2026/papers/Li_Exploring_the_Underwater_World_Segmentation_without_Extra_Training_CVPR_2026_paper.pdf}
}

@inproceedings{fcn,
  title = {{Fully convolutional networks for semantic segmentation}},
  author = {Long, Jonathan and Shelhamer, Evan and Darrell, Trevor},
  booktitle = {CVPR},
  year = {2015},
  doi = {10.1109/cvpr.2015.7298965},
  url = {https://doi.org/10.1109/cvpr.2015.7298965}
}

@inproceedings{unet,
  title = {{U-Net: Convolutional Networks for Biomedical Image Segmentation}},
  author = {Ronneberger, Olaf and Fischer, Philipp and Brox, Thomas},
  booktitle = {MICCAI},
  year = {2015},
  doi = {10.1007/978-3-319-24574-4_28},
  url = {https://doi.org/10.1007/978-3-319-24574-4_28}
}

@article{watergan,
  title = {{WaterGAN: Unsupervised Generative Network to Enable Real-time Color Correction of Monocular Underwater Images}},
  author = {Li, Jie and Skinner, Katherine A. and Eustice, Ryan M. and Johnson-Roberson, Matthew},
  journal = {IEEE Robotics and Automation Letters},
  year = {2018},
  doi = {10.1109/lra.2017.2730363},
  url = {https://doi.org/10.1109/lra.2017.2730363}
}

@article{u2net,
  title = {{U2-Net: Going deeper with nested U-structure for salient object detection}},
  author = {Qin, Xuebin and Zhang, Zichen and Huang, Chenyang and Dehghan, Masood and Zaiane, Osmar R. and Jagersand, Martin},
  journal = {Pattern Recognition},
  year = {2020},
  doi = {10.1016/j.patcog.2020.107404},
  url = {https://doi.org/10.1016/j.patcog.2020.107404}
}

@article{masnet,
  title = {{MASNet: A Robust Deep Marine Animal Segmentation Network}},
  author = {Fu, Zhenqi and Chen, Ruizhe and Huang, Yue and Cheng, En and Ding, Xinghao and Ma, Kai-Kuang},
  journal = {IEEE Journal of Oceanic Engineering},
  year = {2024},
  doi = {10.1109/joe.2023.3252760},
  url = {https://doi.org/10.1109/joe.2023.3252760}
}

@article{tcusod,
  title = {{USOD10K: A New Benchmark Dataset for Underwater Salient Object Detection}},
  author = {Hong, Lin and Wang, Xin and Zhang, Gan and Zhao, Ming},
  journal = {IEEE Transactions on Image Processing},
  year = {2025},
  doi = {10.1109/tip.2023.3266163},
  url = {https://doi.org/10.1109/tip.2023.3266163}
}

@inproceedings{transformer,
  title = {{Attention Is All You Need}},
  author = {Vaswani, Ashish and Shazeer, Noam and Parmar, Niki and Uszkoreit, Jakob and Jones, Llion and Gomez, Aidan N. and Kaiser, Lukasz and Polosukhin, Illia},
  year = {2017},
  url = {https://proceedings.neurips.cc/paper/2017/hash/3f5ee243547dee91fbd053c1c4a845aa-Abstract.html},
  booktitle = {NeurIPS},
}

@inproceedings{detr,
  title = {{End-to-End Object Detection with Transformers}},
  author = {Carion, Nicolas and Massa, Francisco and Synnaeve, Gabriel and Usunier, Nicolas and Kirillov, Alexander and Zagoruyko, Sergey},
  booktitle = {ECCV},
  year = {2020},
  doi = {10.1007/978-3-030-58452-8_13},
  url = {https://doi.org/10.1007/978-3-030-58452-8_13}
}

@InProceedings{queryinst,
    author    = {Fang, Yuxin and Yang, Shusheng and Wang, Xinggang and Li, Yu and Fang, Chen and Shan, Ying and Feng, Bin and Liu, Wenyu},
    title     = {{Instances As Queries}},
    booktitle = {ICCV},
    month     = {October},
    year      = {2021},
}

@InProceedings{mask2former,
    author    = {Cheng, Bowen and Misra, Ishan and Schwing, Alexander G. and Kirillov, Alexander and Girdhar, Rohit},
    title     = {{Masked-Attention Mask Transformer for Universal Image Segmentation}},
    booktitle = {CVPR},
    month     = {June},
    year      = {2022},
}

@inproceedings{segformer,
  title = {{SegFormer: Simple and Efficient Design for Semantic Segmentation with Transformers}},
  author = {Xie, Enze and Wang, Wenhai and Yu, Zhiding and Anandkumar, Anima and Alvarez, Jose M. and Luo, Ping},
  year = {2021},
  url = {https://proceedings.neurips.cc/paper/2021/hash/64f1f27bf1b4ec22924fd0acb550c235-Abstract.html},
  booktitle = {NeurIPS},
}

@inproceedings{watermask,
  title     = {{WaterMask}: Instance Segmentation for Underwater Imagery},
  author    = {Lian, Shijie and Li, Hua and Cong, Runmin
               and Li, Suqi and Zhang, Wei and Kwong, Sam},
  booktitle = {ICCV},
  year      = {2023},
  url       = {https://openaccess.thecvf.com/content/ICCV2023/html/Lian_WaterMask_Instance_Segmentation_for_Underwater_Imagery_ICCV_2023_paper.html}
}

@article{uwsegformer,
  title   = {Improving underwater semantic segmentation with underwater
             image quality attention and multi-scale aggregation attention},
  author  = {Zuo, Xin and Jiang, Jiaran and Shen, Jifeng and Yang, Wankou},
  journal = {Pattern Analysis and Applications},
  year    = {2025},
  doi     = {10.1007/s10044-025-01460-7}
}

@article{uissnet,
  title   = {{UISS-Net}: Underwater Image Semantic Segmentation Network
             for improving boundary segmentation accuracy of underwater images},
  author  = {He, ZhiQian and Cao, LiJie and Luo, JiaLu and Xu, XiaoQing
             and Tang, JiaYi and Xu, JianHao and Xu, GengYan and Chen, ZiWen},
  journal = {Aquaculture International},
  year    = {2024},
  doi     = {10.1007/s10499-024-01439-x}
}

@inproceedings{caveseg,
  title     = {{CaveSeg}: Deep Semantic Segmentation and Scene Parsing
               for Autonomous Underwater Cave Exploration},
  author    = {Abdullah, Adnan and Barua, Titon and Tibbetts, Reagan
               and Chen, Zijie and Islam, Md Jahidul and Rekleitis, Ioannis},
  booktitle = {ICRA},
  year      = {2024},
  doi       = {10.1109/ICRA57147.2024.10611543}
}

@InProceedings{freeseg,
    author    = {Qin, Jie and Wu, Jie and Yan, Pengxiang and Li, Ming and Yuxi, Ren and Xiao, Xuefeng and Wang, Yitong and Wang, Rui and Wen, Shilei and others},
    title     = {{FreeSeg: Unified, Universal and Open-Vocabulary Image Segmentation}},
    booktitle = {CVPR},
    month     = {June},
    year      = {2023},
}

@inproceedings{san,
  title = {{Side Adapter Network for Open-Vocabulary Semantic Segmentation}},
  author = {Xu, Mengde and Zhang, Zheng and Wei, Fangyun and Hu, Han and Bai, Xiang},
  booktitle = {CVPR},
  year = {2023},
  doi = {10.1109/cvpr52729.2023.00288},
  url = {https://doi.org/10.1109/cvpr52729.2023.00288}
}

@inproceedings{odise,
  title = {{Open-Vocabulary Panoptic Segmentation with Text-to-Image Diffusion Models}},
  author = {Xu, Jiarui and Liu, Sifei and Vahdat, Arash and Byeon, Wonmin and Wang, Xiaolong and De Mello, Shalini},
  booktitle = {CVPR},
  year = {2023},
  doi = {10.1109/cvpr52729.2023.00289},
  url = {https://doi.org/10.1109/cvpr52729.2023.00289}
}

@inproceedings{scan,
  title = {{Open-Vocabulary Segmentation with Semantic-Assisted Calibration}},
  author = {Liu, Yong and Bai, Sule and Li, Guanbin and Wang, Yitong and Tang, Yansong},
  booktitle = {CVPR},
  year = {2024},
  doi = {10.1109/cvpr52733.2024.00335},
  url = {https://doi.org/10.1109/cvpr52733.2024.00335}
}

@inproceedings{catseg,
  title = {{CAT-Seg: Cost Aggregation for Open-Vocabulary Semantic Segmentation}},
  author = {Cho, Seokju and Shin, Heeseong and Hong, Sunghwan and Arnab, Anurag and Seo, Paul Hongsuck and Kim, Seungryong},
  booktitle = {CVPR},
  year = {2024},
  doi = {10.1109/cvpr52733.2024.00394},
  url = {https://doi.org/10.1109/cvpr52733.2024.00394}
}

@article{errseg,
  title = {{Efficient redundancy reduction for open-vocabulary semantic segmentation}},
  author = {Chen, Lin and Yang, Qi and Ding, Kun and Li, Zhihao and Shen, Gang and Li, Fei and Cao, Qiyuan and Xiang, Shiming},
  journal = {Neurocomputing},
  year = {2026},
  doi = {10.1016/j.neucom.2025.132229},
  url = {https://doi.org/10.1016/j.neucom.2025.132229}
}

@inproceedings{clip,
  title     = {Learning Transferable Visual Models From Natural Language Supervision},
  author    = {Radford, Alec and Kim, Jong Wook and Hallacy, Chris
               and Ramesh, Aditya and Goh, Gabriel and Agarwal, Sandhini
               and Sastry, Girish and Askell, Amanda and Mishkin, Pamela and others},
  booktitle = {ICML},
  series    = {Proceedings of Machine Learning Research},
  year      = {2021},
  url       = {https://proceedings.mlr.press/v139/radford21a.html}
}

@article{siglip2,
  title = {{SigLIP 2: Multilingual Vision-Language Encoders with Improved Semantic Understanding, Localization, and Dense Features}},
  author = {Tschannen, Michael and Gritsenko, Alexey and Wang, Xiao and Naeem, Muhammad Ferjad and Alabdulmohsin, Ibrahim and Parthasarathy, Nikhil and Evans, Talfan and Beyer, Lucas and Xia, Ye and others},
  journal = {arXiv preprint arXiv:2502.14786},
  year = {2025},
  url = {https://arxiv.org/abs/2502.14786}
}

@inproceedings{maskclip,
  title = {{Extract Free Dense Labels from CLIP}},
  author = {Zhou, Chong and Loy, Chen Change and Dai, Bo},
  booktitle = {ECCV},
  year = {2022},
  doi = {10.1007/978-3-031-19815-1_40},
  url = {https://doi.org/10.1007/978-3-031-19815-1_40}
}

@article{clipsurgery,
  title = {{A closer look at the explainability of Contrastive language-image pre-training}},
  author = {Li, Yi and Wang, Hualiang and Duan, Yiqun and Zhang, Jiheng and Li, Xiaomeng},
  journal = {Pattern Recognition},
  year = {2025},
  doi = {10.1016/j.patcog.2025.111409},
  url = {https://doi.org/10.1016/j.patcog.2025.111409}
}

@inproceedings{naclip,
  title = {{Pay Attention to Your Neighbours: Training-Free Open-Vocabulary Semantic Segmentation}},
  author = {Hajimiri, Sina and Ayed, Ismail Ben and Dolz, Jose},
  booktitle = {WACV},
  year = {2025},
  doi = {10.1109/wacv61041.2025.00495},
  url = {https://doi.org/10.1109/wacv61041.2025.00495}
}

@inproceedings{sclip,
  title     = {{SCLIP}: Rethinking Self-Attention for Dense Vision-Language Inference},
  author    = {Wang, Feng and Mei, Jieru and Yuille, Alan},
  booktitle = {ECCV},
  year      = {2024},
  doi       = {10.1007/978-3-031-72664-4_18}
}

@inproceedings{clearclip,
  title     = {{ClearCLIP}: Decomposing {CLIP} Representations
               for Dense Vision-Language Inference},
  author    = {Lan, Mengcheng and Chen, Chaofeng and Ke, Yiping
               and Wang, Xinjiang and Feng, Litong and Zhang, Wayne},
  booktitle = {ECCV},
  year      = {2024},
  doi       = {10.1007/978-3-031-72970-6_9}
}

@InProceedings{itaclip,
    author    = {Ayd{\i}n, M. Arda and \c{C}{\i}rpar, Efe Mert and Abdinli, Elvin and Unal, Gozde and Sahin, Yusuf H.},
    title     = {{ITACLIP: Boosting Training-Free Semantic Segmentation with Image, Text, and Architectural Enhancements}},
    booktitle = {CVPR Workshops},
    month     = {June},
    year      = {2025},
}

@article{scclip,
  title = {{Self-Calibrated CLIP for Training-Free Open-Vocabulary Segmentation}},
  author = {Bai, Sule and Liu, Yong and Han, Yifei and Zhang, Haoji and Tang, Yansong and Zhou, Jie and Lu, Jiwen},
  journal = {IEEE Transactions on Image Processing},
  year = {2025},
  doi = {10.1109/tip.2025.3639996},
  url = {https://doi.org/10.1109/tip.2025.3639996}
}

@inproceedings{car,
  title = {{CLIP as RNN: Segment Countless Visual Concepts without Training Endeavor}},
  author = {Sun, Shuyang and Li, Runjia and Torr, Philip and Gu, Xiuye and Li, Siyang},
  booktitle = {CVPR},
  year = {2024},
  doi = {10.1109/cvpr52733.2024.01251},
  url = {https://doi.org/10.1109/cvpr52733.2024.01251}
}

@inproceedings{lavg,
  title = {{In Defense of Lazy Visual Grounding for Open-Vocabulary Semantic Segmentation}},
  author = {Kang, Dahyun and Cho, Minsu},
  booktitle = {ECCV},
  year = {2024},
  doi = {10.1007/978-3-031-72940-9_9},
  url = {https://doi.org/10.1007/978-3-031-72940-9_9}
}

@inproceedings{ovdiff,
  title = {{Diffusion Models for Open-Vocabulary Segmentation}},
  author = {Karazija, Laurynas and Laina, Iro and Vedaldi, Andrea and Rupprecht, Christian},
  booktitle = {ECCV},
  year = {2024},
  doi = {10.1007/978-3-031-72652-1_18},
  url = {https://doi.org/10.1007/978-3-031-72652-1_18}
}

@inproceedings{freeda,
  title = {{Training-Free Open-Vocabulary Segmentation with Offline Diffusion-Augmented Prototype Generation}},
  author = {Barsellotti, Luca and Amoroso, Roberto and Cornia, Marcella and Baraldi, Lorenzo and Cucchiara, Rita},
  booktitle = {CVPR},
  year = {2024},
  doi = {10.1109/cvpr52733.2024.00354},
  url = {https://doi.org/10.1109/cvpr52733.2024.00354}
}

@inproceedings{fossil,
  title = {{FOSSIL: Free Open-Vocabulary Semantic Segmentation through Synthetic References Retrieval}},
  author = {Barsellotti, Luca and Amoroso, Roberto and Baraldi, Lorenzo and Cucchiara, Rita},
  booktitle = {WACV},
  year = {2024},
  doi = {10.1109/wacv57701.2024.00149},
  url = {https://doi.org/10.1109/wacv57701.2024.00149}
}

@InProceedings{dino,
    author    = {Caron, Mathilde and Touvron, Hugo and Misra, Ishan and J\'egou, Herv\'e and Mairal, Julien and Bojanowski, Piotr and Joulin, Armand},
    title     = {{Emerging Properties in Self-Supervised Vision Transformers}},
    booktitle = {ICCV},
    month     = {October},
    year      = {2021},
}

@inproceedings{proxyclip,
  title     = {{ProxyCLIP}: Proxy Attention Improves {CLIP}
               for Open-Vocabulary Segmentation},
  author    = {Lan, Mengcheng and Chen, Chaofeng and Ke, Yiping
               and Wang, Xinjiang and Feng, Litong and Zhang, Wayne},
  booktitle = {ECCV},
  year      = {2024},
  doi       = {10.1007/978-3-031-73113-6_5}
}

@inproceedings{cass,
  title = {{Distilling Spectral Graph for Object-Context Aware Open-Vocabulary Semantic Segmentation}},
  author = {Kim, Chanyoung and Ju, Dayun and Han, Woojung and Yang, Ming-Hsuan and Hwang, Seong Jae},
  booktitle = {CVPR},
  year = {2025},
  doi = {10.1109/cvpr52734.2025.01400},
  url = {https://doi.org/10.1109/cvpr52734.2025.01400}
}

@InProceedings{sam,
    author    = {Kirillov, Alexander and Mintun, Eric and Ravi, Nikhila and Mao, Hanzi and Rolland, Chloe and Gustafson, Laura and Xiao, Tete and Whitehead, Spencer and Berg, Alexander C. and others},
    title     = {{Segment Anything}},
    booktitle = {ICCV},
    month     = {October},
    year      = {2023},
}

@inproceedings{sam2,
  title = {{SAM 2: Segment Anything in Images and Videos}},
  author = {Ravi, Nikhila and Gabeur, Valentin and Hu, Yuan-Ting and Hu, Ronghang and Ryali, Chaitanya and Ma, Tengyu and Khedr, Haitham and R{\"a}dle, Roman and Rolland, Chloe and others},
  year = {2025},
  url = {https://proceedings.iclr.cc/paper_files/paper/2025/hash/45c1f6a8cbf2da59ebf2c802b4f742cd-Abstract-Conference.html},
  booktitle = {ICLR}
}

@article{dbaclip,
  title = {{Tuning-Free Universally-Supervised Semantic Segmentation}},
  author = {Yang, Xiaobo and Gong, Xiaojin},
  journal = {IEEE Access},
  year = {2024},
  doi = {10.1109/access.2024.3512379},
  url = {https://doi.org/10.1109/access.2024.3512379}
}

@inproceedings{trident,
  title = {{Harnessing Vision Foundation Models for High-Performance, Training-Free Open Vocabulary Segmentation}},
  author = {Shi, Yuheng and Dong, Minjing and Xu, Chang},
  booktitle = {ICCV},
  year = {2025},
  doi = {10.1109/iccv51701.2025.02180},
  url = {https://doi.org/10.1109/iccv51701.2025.02180}
}

@inproceedings{corrclip,
  title     = {{CorrCLIP}: Reconstructing Patch Correlations in {CLIP}
               for Open-Vocabulary Semantic Segmentation},
  author    = {Zhang, Dengke and Liu, Fagui and Tang, Quan},
  booktitle = {ICCV},
  year      = {2025},
  url       = {https://openaccess.thecvf.com/content/ICCV2025/html/Zhang_CorrCLIP_Reconstructing_Patch_Correlations_in_CLIP_for_Open-Vocabulary_Semantic_Segmentation_ICCV_2025_paper.html}
}

@article{tag,
  title = {{TAG: Calibrating SAM3 for Universal Image Segmentation without Dense Supervision}},
  author = {Zhu, Hao and Sun, Heyu and Jin, Shuo and Xiao, Jiayu and Dai, Feng},
  journal = {arXiv preprint arXiv:2610.14651
        
        
        
        
        
        
        
        
        
        
        
        },
  year = {2026},
  url = {https://arxiv.org/abs/2610.14651}
}

@InProceedings{coralscop,
    author    = {Zheng, Ziqiang and Liang, Haixin and Hua, Binh-Son and Wong, Yue Him and Ang, Jr, Put and Chui, Apple Pui Yi and Yeung, Sai-Kit},
    title     = {{CoralSCOP: Segment any COral Image on this Planet}},
    booktitle = {CVPR},
    month     = {June},
    year      = {2024},
}

@inproceedings{marineinst,
  title = {{MarineInst: A Foundation Model for Marine Image Analysis with Instance Visual Description}},
  author = {Zheng, Ziqiang and Chen, Yiwei and Zeng, Huimin and Vu, Tuan-Anh and Hua, Binh-Son and Yeung, Sai-Kit},
  booktitle = {ECCV},
  year = {2024},
  doi = {10.1007/978-3-031-72627-9_14},
  url = {https://doi.org/10.1007/978-3-031-72627-9_14}
}

@article{marinegpt,
  title = {{MarineGPT: Unlocking Secrets of Ocean to the Public}},
  author = {Zheng, Ziqiang and Zhang, Jipeng and Vu, Tuan-Anh and Diao, Shizhe and Tim, Yue Him Wong and Yeung, Sai-Kit},
  journal = {arXiv preprint arXiv:2310.13596
        
        
        
        
        
        
        
        
        
        
        
        },
  year = {2023},
  url = {https://arxiv.org/abs/2310.13596}
}

@inproceedings{sam3,
 author = {Carion, Nicolas and Gustafson, Laura and Hu, Yuan-Ting and Debnath, Shoubhik and Hu, Ronghang and Suris Coll-Vinent, Didac and Ryali, Chaitanya and Alwala, Kalyan Vasudev and Khedr, Haitham and others},
 booktitle = {ICLR},
 title = {{SAM} 3: Segment Anything with Concepts},
 url = {https://proceedings.iclr.cc/paper_files/paper/2026/file/e0982cbc81401df3430ee1ff780dc7a2-Paper-Conference.pdf},
 year = {2026}
}

@inproceedings{bodla2017softnms,
  author = {Bodla, Navaneeth and Singh, Bharat and Chellappa, Rama and Davis, Larry S.},
  title = {{Soft-NMS} -- Improving Object Detection With One Line of Code},
  booktitle = {ICCV},
  year = {2017},
  url = {https://openaccess.thecvf.com/content_iccv_2017/html/Bodla_Soft-NMS_--_Improving_ICCV_2017_paper.html}
}

@article{nielsen2009centroids,
  author = {Nielsen, Frank and Nock, Richard},
  title = {Sided and Symmetrized {Bregman} Centroids},
  journal = {IEEE Transactions on Information Theory},
  year = {2009},
  doi = {10.1109/TIT.2009.2018176},
  url = {https://www.lix.polytechnique.fr/Labo/Frank.Nielsen/pdf/2009-BregmanCentroids-TIT.pdf}
}

@article{genest1986pooling,
  author = {Genest, Christian and Zidek, James V.},
  title = {Combining Probability Distributions: A Critique and an Annotated Bibliography},
  journal = {Statistical Science},
  year = {1986},
  doi = {10.1214/ss/1177013825},
  url = {https://doi.org/10.1214/ss/1177013825}
}

@misc{groundedsam2,
  title={{Grounded SAM 2}: Ground and Track Anything in Videos with {Grounding DINO}, {Florence-2} and {SAM 2}},
  author={{IDEA Research}},
  year={2024},
  howpublished={\url{https://github.com/IDEA-Research/Grounded-SAM-2}}
}

@article{eovsam,
  title={{EOVSAM}: Efficient Open-Vocabulary Segmentation with {SAM 3} in One Pass},
  author={Peng, Haomin and Li, Yongkang and Liu, Zhaoxiang and Jin, Xiaojie and Lian, Shiguo and Wei, Yunchao and Wang, Xinggang},
  journal={arXiv preprint arXiv:2608.02284
        
        
        
        },
  year={2026},
  url={https://arxiv.org/abs/2608.02284}
}

@inproceedings{zip,
  title={The Devil is in the Object Boundary: Towards Annotation-free Instance Segmentation using Foundation Models},
  author={Shi, Cheng and Yang, Sibei},
  booktitle={ICLR},
  year={2024},
  url={https://openreview.net/forum?id=4JbrdrHxYy}
}

@inproceedings{vlsam,
  title={Training-Free Open-Ended Object Detection and Segmentation via Attention as Prompts},
  author={Lin, Zhiwei and Wang, Yongtao and Tang, Zhi},
  booktitle={NeurIPS},
  year={2024},
  url={https://arxiv.org/abs/2410.05963}
}

@inproceedings{dcrsam,
  title     = {Efficient {SAM3} Adaptation for Multi-Class Semantic
               Segmentation via Dense Competitive Representations},
  author    = {Liao, Wenbin and Zhu, Hao and Ma, Yike
               and Jiang, Hao and Dai, Feng},
  booktitle = {NeurIPS},
  year      = {2026},
  url       = {https://arxiv.org/abs/2610.27960}
}

@article{activesam,
  title   = {{ActiveSAM}: Fast and Accurate Open-Vocabulary
             Semantic Segmentation with Frozen {SAM} 3},
  author  = {Tien, Tran Dinh and Shen, Zhiqiang},
  journal = {arXiv preprint arXiv:2606.16996
        
        },
  year    = {2026},
  url     = {https://arxiv.org/abs/2606.16996}
}

@inproceedings{ovseg,
  title     = {Open-Vocabulary Semantic Segmentation with Mask-Adapted {CLIP}},
  author    = {Liang, Feng and Wu, Bichen and Dai, Xiaoliang and Li, Kunpeng and Zhao, Yinan and Zhang, Hang and Zhang, Peizhao and Vajda, Peter and Marculescu, Diana},
  booktitle = {CVPR},
  year      = {2023},
  url       = {https://openaccess.thecvf.com/content/CVPR2023/html/Liang_Open-Vocabulary_Semantic_Segmentation_With_Mask-Adapted_CLIP_CVPR_2023_paper.html}
}

@inproceedings{fcclip,
  title     = {Convolutions Die Hard: Open-Vocabulary Segmentation with Single Frozen Convolutional {CLIP}},
  author    = {Yu, Qihang and He, Ju and Deng, Xueqing and Shen, Xiaohui and Chen, Liang-Chieh},
  booktitle = {NeurIPS},
  year      = {2023},
  url       = {https://proceedings.neurips.cc/paper_files/paper/2023/hash/661caac7729aa7d8c6b8ac0d39ccbc6a-Abstract-Conference.html}
}

@inproceedings{maftplus,
  title     = {Collaborative Vision-Text Representation Optimizing for Open-Vocabulary Segmentation},
  author    = {Jiao, Siyu and Zhu, Hongguang and Huang, Jiannan and Zhao, Yao and Wei, Yunchao and Shi, Humphrey},
  booktitle = {ECCV},
  year      = {2024},
  url       = {https://doi.org/10.1007/978-3-031-73414-4_23}
}

@inproceedings{eovseg,
  title     = {{EOV-Seg}: Efficient Open-Vocabulary Panoptic Segmentation},
  author    = {Niu, Hongwei and Hu, Jie and Lin, Jianghang and Jiang, Guannan and Zhang, Shengchuan},
  booktitle = {AAAI},
  year      = {2025},
  url       = {https://doi.org/10.1609/aaai.v39i6.32669}
}

@inproceedings{convnext,
  title     = {A {ConvNet} for the 2020s},
  author    = {Liu, Zhuang and Mao, Hanzi and Wu, Chao-Yuan and Feichtenhofer, Christoph and Darrell, Trevor and Xie, Saining},
  booktitle = {CVPR},
  year      = {2022},
  url       = {https://openaccess.thecvf.com/content/CVPR2022/html/Liu_A_ConvNet_for_the_2020s_CVPR_2022_paper.html}
}

@inproceedings{coco,
  title     = {{Microsoft COCO}: Common Objects in Context},
  author    = {Lin, Tsung-Yi and Maire, Michael and Belongie, Serge and Hays, James and Perona, Pietro and Ramanan, Deva and Doll{\'a}r, Piotr and Zitnick, C. Lawrence},
  booktitle = {ECCV},
  year      = {2014},
  url       = {https://doi.org/10.1007/978-3-319-10602-1_48}
}

@inproceedings{ade20k,
  title     = {Scene Parsing Through {ADE20K} Dataset},
  author    = {Zhou, Bolei and Zhao, Hang and Puig, Xavier and Fidler, Sanja and Barriuso, Adela and Torralba, Antonio},
  booktitle = {CVPR},
  year      = {2017},
  url       = {https://openaccess.thecvf.com/content_cvpr_2017/html/Zhou_Scene_Parsing_Through_CVPR_2017_paper.html}
}

@inproceedings{groundingdino,
  title     = {{Grounding DINO}: Marrying {DINO} with Grounded Pre-Training for Open-Set Object Detection},
  author    = {Liu, Shilong and Zeng, Zhaoyang and Ren, Tianhe and Li, Feng and Zhang, Hao and Yang, Jie and Jiang, Qing and Li, Chunyuan and Yang, Jianwei and others},
  booktitle = {ECCV},
  year      = {2024},
  url       = {https://doi.org/10.1007/978-3-031-72970-6_3}
}

@inproceedings{cogvlm,
  title     = {{CogVLM}: Visual Expert for Pretrained Language Models},
  author    = {Wang, Weihan and Lv, Qingsong and Yu, Wenmeng and Hong, Wenyi and Qi, Ji and Wang, Yan and Ji, Junhui and Yang, Zhuoyi and Zhao, Lei and others},
  booktitle = {NeurIPS},
  year      = {2024},
  url       = {https://proceedings.neurips.cc/paper_files/paper/2024/hash/dc06d4d2792265fb5454a6092bfd5c6a-Abstract-Conference.html}
}

@inproceedings{heskes1997logpool,
  author    = {Heskes, Tom},
  title     = {Selecting Weighting Factors in Logarithmic Opinion Pools},
  booktitle = {NeurIPS},
  year      = {1997},
  url       = {https://papers.nips.cc/paper_files/paper/1997/file/59f51fd6937412b7e56ded1ea2470c25-Paper.pdf}
}

@book{fishbase,
  editor    = {Froese, Rainer and Pauly, Daniel},
  title     = {{FishBase}},
  publisher = {World Wide Web electronic publication},
  year      = {2026},
  url       = {https://www.fishbase.org},
  note      = {\url{https://www.fishbase.org}}
}
}

\clearpage
\setcounter{page}{1}
\appendix
\startcontents[uovsamappendix]

\newcommand{\uovsamSupplementContents}{%
  \par\begin{minipage}{\textwidth}
  \normalsize
  \setlength{\parindent}{0pt}
  We organize the appendix into experimental setup, additional quantitative results, and additional qualitative results.
  \par\medskip
  \printcontents[uovsamappendix]{}{1}{\setcounter{tocdepth}{2}}
  \vskip 0.12in
  \hrule
  \end{minipage}\par
}

\begingroup
\patchcmd{\maketitlesupplementary}
  {\vspace{1.0em}}
  {\vspace{1.0em}\uovsamSupplementContents\vspace{1.0em}}
  {}
  {\PackageError{uovsam}{Could not add the supplementary contents}{Check the maketitlesupplementary definition in cvpr.sty.}}
\maketitlesupplementary
\endgroup

\section{Detailed Experimental Setup}
\label{sec:supp_setup}

\subsection{Implementation Details}
\label{sec:supp_settings}
\label{sec:supp_implementation}

\smallskip
\noindent\textbf{Shared region processing.}
For both tasks, frozen SAM3~\cite{sam3} proposes regions, and frozen SigLIP2 SO400M/14~\cite{siglip2} compares each region with the full category vocabulary as described in \textcolor{mylinkcolor}{\S\ref{sec:alignment}} of the main paper.
SAM3 encodes each image once at 1,008 pixels per side. Across all prompts, we retain the 300 proposals with the highest native confidence, which combines object confidence with the predicted presence of the queried concept.
We resize mask logits to the original image resolution, binarize at a mask probability of 0.5, and expand each bounding box by 15\% about its center.
We enforce a minimum crop side of 24 pixels, clip to the image, and resize each crop to 384 pixels per side for SigLIP2.

\smallskip
\noindent\textbf{Inference protocol for OVIS.}
On MARIS~\cite{maris}, instance arbitration (\textcolor{mylinkcolor}{\S\ref{sec:instance}}) starts from the 100 proposals with the highest native confidence. SigLIP2 assigns each RGB crop its most probable class from the 115-category vocabulary.
We rank instances by the product of native confidence and the probability of the reassigned class, as in \textcolor{mylinkcolor}{Eq.~\ref{eq:init_score}}.
After selecting an instance, we halve the scores of remaining masks with the same predicted class and a mask IoU of at least 0.85 (\textcolor{mylinkcolor}{Eq.~\ref{eq:overlap_graph}}). We then select the next highest-scoring mask.

\smallskip
\noindent\textbf{Inference protocol for OVSS.}
Our shared configuration for semantic aggregation (\textcolor{mylinkcolor}{\S\ref{sec:semantic}}) uses a native confidence threshold of 0.3 on all six UOVSBench datasets~\cite{uovsbench}.
We process the nonempty masks that pass this threshold in descending order of native confidence. We keep at most 100, discarding a candidate if its IoU with any previously retained mask is at least 0.90.
We set the SigLIP2 temperature to 1.0 and average the class probabilities from the RGB crop and a second crop with the background set to midgray, following \textcolor{mylinkcolor}{Eq.~\ref{eq:sem_posterior}}.
Each mask then votes over the full vocabulary at the pixels it covers. In \textcolor{mylinkcolor}{Eq.~\ref{eq:log_pooling}}, we use the same candidate selection rule and semantic temperature. We retain candidate regions with a SAM3 confidence score of at least $q_{\min}=0.3$, rank them by their native SAM3 confidence $g$, and set the SigLIP2 temperature to $T=1.0$. On DUT-USEG, SUIM, and USIS10K, we set $\lambda=0.5$ to give equal weight to regional evidence and SAM3's native pixel evidence. On MAS3K, USIS16K, and AquaOV255, we set $\lambda=0$ and assign pixel labels using regional evidence alone.

\smallskip
\noindent\textbf{Textual Query Design.}
SAM3 prompts are designed to discover candidate regions, whereas SigLIP2 texts serve as semantic anchors to classify these regions across the vocabulary. 
For fish species, we use the common names and descriptions of visible traits in FishBase species accounts~\cite{fishbase} to write our prompts.
For OVIS, each category is represented by a single comprehensive SAM3 query combining its canonical name, common name, superclass, and brief visual cues. 
For instance, the fixed query for a diver reads: \textit{``Diver, scuba diver, a person, a human underwater wearing an air tank, mask and fins.''} 
For OVSS, to handle diverse dense matching, we expand base category names into multiple semantic variants. 
As an example, an aquatic plant category leverages a set of short and contextual concepts such as \textit{``seagrass,''} \textit{``underwater vegetation,''} and \textit{``seagrass meadow.''} 
The total number of generated queries scales naturally with the vocabulary size of the target dataset.

To construct the SigLIP2 semantic anchors for both tasks, we utilize the three template sentences shown in the figure. 
The resulting texts are lowercased and passed through the text encoder. 
We normalize, average, and re-normalize these three sentence embeddings to produce a single, robust semantic anchor per class. 
All prompts are strictly validated against the token limits of both models. 
Crucially, our entire description bank is constructed offline, ensuring that the inference phase requires no image-specific language-model calls.

\begin{figure}[t]
\begin{tcolorbox}[
  width=\linewidth, colback=white, colframe=oursblue!75!black,
  colbacktitle=oursblue!10!white, coltitle=black,
  title={Prompt Templates for UOVSAM},
  fonttitle=\small\bfseries, fontupper=\small, before upper=\raggedright,
  boxrule=0.55pt, arc=1pt, boxsep=0pt,
  left=5pt, right=5pt, top=4pt, bottom=4pt, toptitle=3pt, bottomtitle=3pt]
\newcommand{\promptpattern}[1]{{\footnotesize\color{oursblue!55!black}\ttfamily\detokenize{#1}}}

\textbf{SAM3 Prompts for OVIS}\hfill\textit{One query per class}\par
\vspace{2pt}
\makebox[3.2cm][l]{Baseline} \promptpattern{{name}}\par
\makebox[3.2cm][l]{UOVSAM (Ours)} \promptpattern{{name}, {common_name}, {article} {superclass}, {visual_description}}\par

\vspace{6pt}
\textbf{SAM3 Prompts for OVSS}\hfill\textit{One query per phrase}\par
\vspace{2pt}
\makebox[3.2cm][l]{Base Name} \promptpattern{{name}}\par
\makebox[3.2cm][l]{Short Concept} \promptpattern{{short_concept}}\par
\makebox[3.2cm][l]{Contextual Concept} \promptpattern{underwater {short_concept}}\par

\vspace{6pt}
\textbf{SigLIP2 Prompts for Both Tasks}\hfill\textit{Three texts per class}\par
\vspace{2pt}
\textbullet\enspace \promptpattern{This is a photo of {name}.}\par
\textbullet\enspace \promptpattern{This is an underwater photo of {common_name}.}\par
\textbullet\enspace \promptpattern{This is a photo of {common_name}, {visual_description}.}
\end{tcolorbox}
\end{figure}




\smallskip
\noindent\textbf{Regional support.}
For each retained region $i\in\mathcal K$, let $g_i$ denote its native SAM3 confidence, $p_i(c)$ its SigLIP2 probability for class $c$, and $m_i(x)$ its mask probability at pixel $x$ after resizing the mask logits to the original image resolution.
We retain the soft mask value wherever it exceeds $0.5$ and compute the total regional support at each pixel as
\begin{equation}
\begin{aligned}
\widetilde m_i(x) &= m_i(x)\,\mathbf{1}[m_i(x)>0.5],\\
W(x) &= \sum_{i\in\mathcal K} g_i\,\widetilde m_i(x).
\end{aligned}
\label{eq:supp_support}
\end{equation}
When $W(x)>10^{-8}$, we aggregate the class distributions $p_i$ using
\textcolor{mylinkcolor}{Eq.~\ref{eq:region_consensus}} of the main paper.
At pixels with $W(x)\leq 10^{-8}$, we use the local distribution described below.

\smallskip
\noindent\textbf{Overlapping local windows.}
To compute the local distribution $G$ in
\textcolor{mylinkcolor}{Eq.~\ref{eq:local_completion}} of the main paper,
we extract 45 RGB crops centered on the cells of two grids, one $3\times3$ and one $6\times6$.
For an image of width $W_{\rm img}$ and height $H_{\rm img}$, each window on an $n\times n$ grid spans $2W_{\rm img}/n$ by $2H_{\rm img}/n$ before clipping to the image.
We classify each crop with the same frozen SigLIP2 encoder, category anchors, and temperature used for regional recognition.

Let $P_j(c)$ denote the class probability for crop $j$.
After clipping, its rectangle has center $(\mu_j^x,\mu_j^y)$ and half-sizes $(r_j^x,r_j^y)$.
For a pixel at $x=(u,v)$, the crop receives its largest weight at the center, with the weight decreasing linearly to zero at each edge.
Using $[z]_+=\max(z,0)$, we write
\begin{equation}
w_j(x)=
\left[1-\frac{|u-\mu_j^x|}{r_j^x}\right]_+
\left[1-\frac{|v-\mu_j^y|}{r_j^y}\right]_+ .
\end{equation}
We combine the overlapping crop predictions as
\begin{equation}
G(c\mid x)=
\frac{\sum_j w_j(x)\,P_j(c)}
     {\max\!\left\{\sum_j w_j(x),\,10^{-8}\right\}} .
\label{eq:supp_local}
\end{equation}
We evaluate these weights at the cell centers of a $96\times96$ grid, bilinearly upsample the resulting map to the original resolution, and normalize across classes.
Only pixels with insufficient regional support receive this local prediction.

\smallskip
\noindent\textbf{Native pixel evidence.}
For each SAM3 query $q$, we combine its dense semantic response with the responses of its instance masks before aggregating queries that share an evaluation class.
Let $v_q=\sigma(h_q)$ be the predicted presence probability for query $q$.
We obtain its semantic response $S_q(x)$ by bilinearly resizing the semantic logits to the image resolution and then applying the sigmoid.
Let $\mathcal I_q$ contain the instances returned by $q$ whose native confidence satisfies $g_i>0.5$.
The query response and the corresponding class response are
\begin{equation}
\begin{aligned}
d_q(x) &= v_q \max\!\left\{S_q(x),\,
                 \max_{i\in\mathcal I_q} g_i m_i(x)\right\},\\
d_c(x) &= \max_{q\mapsto c} d_q(x).
\end{aligned}
\label{eq:supp_dense}
\end{equation}
The instance term is zero when $\mathcal I_q$ is empty.
SAM3's native confidence $g_i$ already includes query presence, and the outer factor $v_q$ weights the combined response once more.
We compute these responses before the top-300 proposal selection and the subsequent 100-mask voting limit.
Normalizing $d_c(x)$ across classes gives the native pixel distribution $D(c\mid x)$.
We use a uniform distribution when the total class response is at most $10^{-12}$.

On DUT-USEG, SUIM, and USIS10K, we combine the completed regional distribution $R$ with $D$ using the logarithmic pooling rule~\cite{genest1986pooling} in
\textcolor{mylinkcolor}{Eq.~\ref{eq:log_pooling}} of the main paper.
Before taking logarithms, we floor both distributions at $10^{-6}$.
The fusion weight $\lambda$ is fixed across images within each dataset.
On MAS3K, USIS16K, and AquaOV255, $\lambda=0$, and we assign each pixel the class with the highest regional probability $R(c\mid x)$.

\subsection{Compared Methods}
\label{sec:supp_compared_methods}

\begin{figure*}[t]
  \centering
  \begin{subfigure}[b]{.49\textwidth}
    \centering
    \includegraphics[width=0.92\linewidth]{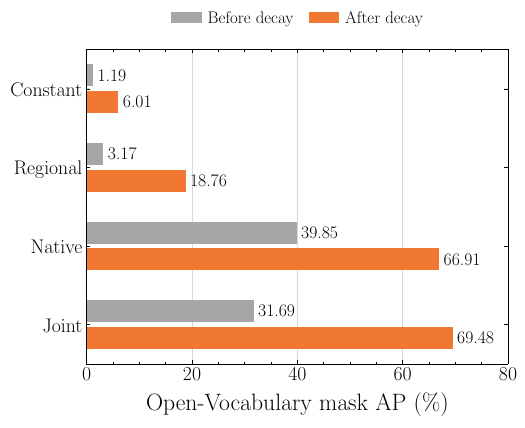}
    \caption{Instance ranking on fixed candidates.}
  \end{subfigure}\hfill
  \begin{subfigure}[b]{.49\textwidth}
    \centering
    \includegraphics[width=0.92\linewidth]{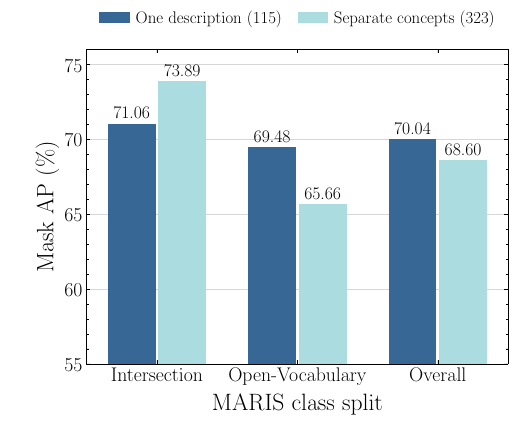}
    \caption{Query expansion across class splits.}
  \end{subfigure}

\caption{\textbf{Instance ranking and query expansion on MARIS.}
  (a) Open-Vocabulary mask AP before (\textcolor[HTML]{A6A6A6}{gray}) and after (\textcolor[HTML]{F07832}{orange}) same-class score decay across different scoring strategies: a uniform constant, peak semantic probability, native SAM3 confidence, and joint scoring. 
  (b) Impact of query design. Splitting comprehensive class descriptions into multiple separate concept queries alters both candidate mask generation and computational overhead. Both ablations are evaluated on the complete validation set.}
  \label{fig:supp_ovis_analysis}
\end{figure*}

\begin{table}[t]
\small
\caption{\textbf{Image and category counts for OVIS and OVSS.}}
\label{tab:supp_datasets}
\centering
\renewcommand{\arraystretch}{1.1}
\setlength{\tabcolsep}{2pt}
\begin{tabularx}{\columnwidth}{l!{\vrule width 0.8pt}Y!{\vrule width 0.4pt}YY}
\noalign{\setlength{\arrayrulewidth}{1.2pt}%
  \csname adl@hline\endcsname\relax\arrayrulewidth
  \hrule height\arrayrulewidth}
\rowcolor{lightgray}
\multicolumn{1}{c!{\vrule width 0.8pt}}{\textbf{Dataset}} & \textbf{Task} & \textbf{Images} & \textbf{Categories} \\
\hline\hline
MARIS & OVIS & 10,439 & 115 \\
DUT-USEG & OVSS & 1,487 & 4 \\
MAS3K & OVSS & 2,910 & 37 \\
SUIM & OVSS & 1,488 & 7 \\
USIS10K & OVSS & 3,190 & 7 \\
USIS16K & OVSS & 16,151 & 158 \\
AquaOV255 & OVSS & 20,722 & 255 \\
\noalign{\setlength{\arrayrulewidth}{1.2pt}%
  \csname adl@hline\endcsname\relax\arrayrulewidth
  \hrule height\arrayrulewidth}
\end{tabularx}
\end{table}

\textcolor{mylinkcolor}{Table~\ref{tab:supp_datasets}} lists the number of evaluation images and categories in each dataset.

\smallskip
\noindent\textbf{Instance segmentation.}
We follow the MARIS evaluation protocol~\cite{maris} and group the methods by their use of MARIS training data.

\noindent\ding{172}~\textbf{\textit{In-domain OVIS.}}
This group includes OVSeg~\cite{ovseg}, ODISE~\cite{odise}, SAN~\cite{san}, FCCLIP~\cite{fcclip}, MAFT+~\cite{maftplus}, EOVSeg~\cite{eovseg}, and MARIS.
These methods train on the MARIS training split and are evaluated on 115 validation
categories. Of these, 41 also appear in the training split and 74 are unseen during
MARIS training.
We report the mask AP values from the lower comparison block of Table~1 in the
MARIS study~\cite{maris}. For the qualitative comparison, we run the ConvNeXt-L~\cite{convnext}
version of MARIS locally.

\noindent\ding{173}~\textbf{\textit{Training-free OVIS.}}
We evaluate frozen SAM3~\cite{sam3} and UOVSAM on the same 10,439 validation
images without training on MARIS. SAM3 uses the 115 official category names as
queries and retains each mask's source label and native confidence.
UOVSAM uses one description per category to propose masks, reassigns each mask
against the full vocabulary with SigLIP2~\cite{siglip2}, and reranks overlapping
instances. In the scoring ablation and label diagnostics, we hold the
description-prompted masks fixed within each comparison.

\smallskip
\noindent\textbf{Semantic segmentation.}
All methods perform inference without additional training on the six UOVSBench datasets. We group them by how
they produce pixel-level predictions.

\noindent\ding{172}~\textbf{\textit{CLIP-based training-free OVSS.}}
We report the ViT-H/14 results from Table~1 of the UOVSBench study~\cite{uovsbench}
for ClearCLIP~\cite{clearclip}, SCLIP~\cite{sclip}, ProxyCLIP~\cite{proxyclip}, Trident~\cite{trident}, CorrCLIP~\cite{corrclip}, and Earth2Ocean.
These methods use CLIP~\cite{clip} to associate spatial image features with category text.
Earth2Ocean further incorporates geometric features and image-specific descriptions
to guide prediction in underwater scenes. We report the published mIoU for each
of the six datasets.

\noindent\ding{173}~\textbf{\textit{Promptable training-free OVSS.}}
We evaluate SAM3 and UOVSAM locally on the same six datasets.
SAM3 queries the official category names and retains the 300 proposals with the
highest native confidence. At each pixel, it assigns the source label of the
proposal with the largest product of native confidence and mask probability.
UOVSAM instead scores each retained region against the full vocabulary and
aggregates the resulting class distributions at the pixels covered by its mask.

\section{Additional Quantitative Results}
\label{sec:supp_quantitative}

\subsection{Ablation Studies}
\label{sec:supp_ablations}

\begin{figure*}[!tp]
  \centering
  \includegraphics[scale=1.2]{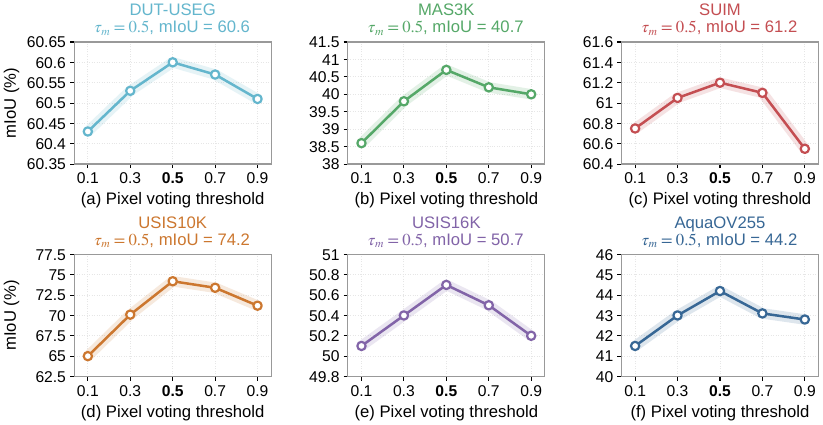}
  \caption{\textbf{Sensitivity to the pixel voting threshold.}
  Panels show one-factor sweeps of the threshold $\tau_m$, where a region contributes to a pixel when its mask probability exceeds this value. 
  Results across the six UOVSBench datasets are shown on separate absolute-mIoU axes. 
  Colored subtitles report the common default setting and its mIoU; bold x-axis ticks identify that setting.}
  \label{fig:ovss_tau_six}

  \par\medskip
  \includegraphics[scale=1.2]{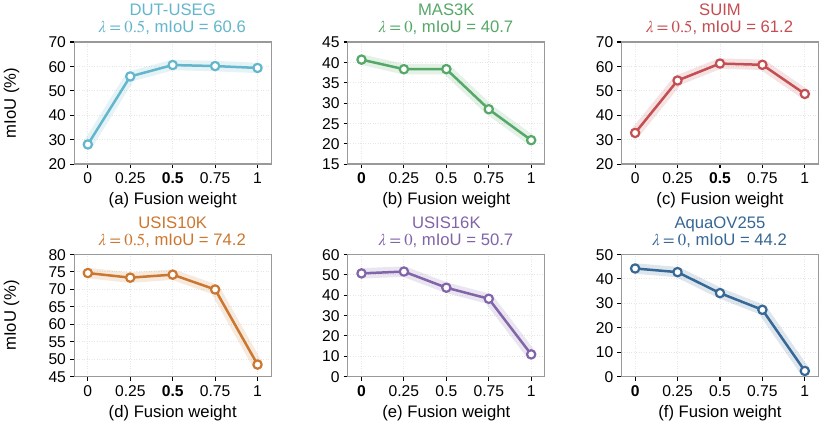}
  \caption{\textbf{Sensitivity to the pixel fusion weight.} 
  We show one-factor sweeps of the balancing weight $\lambda$. 
  A weight of zero uses regional evidence alone, a weight of one uses native SAM3 pixel evidence alone, and intermediate values combine both in log space. 
  Each curve reports mIoU on the same 32-image evaluation subset. 
  Dataset panels, colors, default annotations, and bold x-axis ticks follow above.}
  \label{fig:ovss_lambda_six}
\end{figure*}

\smallskip
\noindent\textbf{Joint Scoring and Redundancy Penalty.}
\textcolor{mylinkcolor}{Figure~\ref{fig:supp_ovis_analysis}(a)}
evaluates scoring rules under a fixed budget of 100 candidate masks per image. 
While native SAM3 confidence initially yields higher AP before decay, this trend decisively reverses when applying an explicit penalty for duplicate masks~\citep[cf.][]{bodla2017softnms} (halving scores at an IoU threshold of 0.85). 
Ultimately, joint scoring—multiplying SAM3 confidence by SigLIP2 semantic probability—coupled with same-class decay achieves a remarkable Open-Vocabulary mask AP of \textbf{69.48\%}, outperforming the native confidence baseline by \textbf{2.57\%}. 
This demonstrates that semantic confidence is crucial for instance ranking, provided that duplicate predictions are properly penalized.

\smallskip
\noindent\textbf{Query Consolidation Strategy.}
\textcolor{mylinkcolor}{Figure~\ref{fig:supp_ovis_analysis}(b)}
compares two SAM3 querying strategies on the MARIS dataset. 
The first formulates a single comprehensive description per class (combining its name, aliases, and visual cues), while the second splits these into multiple separate concept queries. 
Although separating queries slightly improves Intersection AP, it causes a notable degradation in zero-shot generalization, dropping Open-Vocabulary AP to \textbf{65.66\%} (compared to \textbf{69.48\%} achieved by the single description). 
Consequently, we adopt one unified description per class for all main OVIS experiments, securing superior overall performance while maintaining high computational efficiency with significantly fewer queries.


\begin{figure}[!t]
\centering\includegraphics[width=0.92\columnwidth]{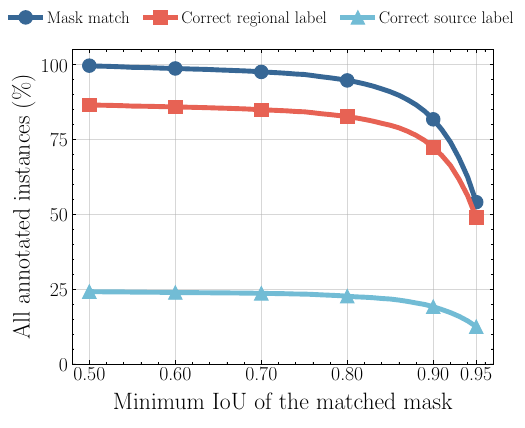}
\caption{\textbf{Decoupling localization and classification in SAM3.} The top curve shows SAM3 mask match rates for 11,437 instances across varying IoU thresholds. The lower curves additionally require correct categorical labels from either native text prompts or our regional SigLIP2 alignment.}
\label{fig:gallery_maris_match}
\end{figure}

\smallskip
\noindent\textbf{Sensitivity protocol.} To assess sensitivity to individual design choices in our Collaborative Semantic Aggregation module, we vary the pixel voting threshold $\tau_m$ for regional evidence fusion (\textcolor{mylinkcolor}{Eq.~\ref{eq:region_consensus}}) and the contextual balancing weight $\lambda$ (\textcolor{mylinkcolor}{Eq.~\ref{eq:log_pooling}}) one at a time. All remaining parameters retain the shared default configuration. \textcolor{mylinkcolor}{Figure~\ref{fig:ovss_tau_six}} and \textcolor{mylinkcolor}{Figure~\ref{fig:ovss_lambda_six}} report the absolute mIoU across the six UOVSBench datasets, with the optimal defaults highlighted in each sweep.

\smallskip
\noindent\textbf{Stable performance across pixel voting thresholds.} \textcolor{mylinkcolor}{Figure~\ref{fig:ovss_tau_six}} varies $\tau_m$ from 0.1 to 0.9. Across all six evaluated datasets, the optimal performance consistently converges at the shared default of $\tau_m = 0.5$. The maximum within-dataset mIoU spans are relatively constrained on datasets like DUT-USEG (0.17 points) and USIS16K (0.6 points), demonstrating robust stability. This consistent peak indicates that $\tau_m = 0.5$ effectively balances the retention of valid regional evidence ($\mathcal{J}_i(c)$) and the suppression of low-confidence mask noise, supporting a single shared threshold across diverse underwater domains without requiring dataset-specific tuning.

\smallskip
\noindent\textbf{Impact of contextual evidence fusion.} \textcolor{mylinkcolor}{Figure~\ref{fig:ovss_lambda_six}} varies the logarithmic pooling weight $\lambda$ from 0 to 1, revealing domain-specific behaviors in balancing region-centric and pixel-centric context. For DUT-USEG, SUIM, and USIS10K, applying a balanced fusion ($\lambda = 0.5$) significantly improves mIoU over pure regional aggregation ($\lambda = 0$). This confirms that integrating SAM3's native pixel-level response $\bar{D}(c \mid x)$ successfully sharpens complex object boundaries via the mode-seeking formulation described in \textcolor{mylinkcolor}{Eq.~\ref{eq:log_pooling}}. Conversely, on MAS3K, USIS16K, and AquaOV255, heavily weighting the regional consensus ($\lambda = 0$) yields the best results. This comparison highlights the flexibility of our probabilistic fusion: it allows the framework to lean on holistic regional semantics when local pixel variations are noisy, while dynamically exploiting fine-grained pixel context when boundary details are reliable.

\begin{table}[!t]
\small
\caption{\textbf{Label accuracy at fixed mask geometry on MARIS.}
We compare SAM3 and frozen SigLIP2 label accuracy (\%) using
identical matched masks, grouped by mask IoU with ground truth.
Each matched instance contributes once.}
\label{tab:copy_matched}
\centering
\begingroup
\definecolor{matchedsummarybg}{HTML}{FFF6EC}
\renewcommand{\arraystretch}{1.1}
\setlength{\tabcolsep}{2pt}
\begin{tabularx}{\columnwidth}{l!{\vrule width 0.8pt}Y!{\vrule width 0.4pt}YY}
\noalign{\setlength{\arrayrulewidth}{1.2pt}%
  \csname adl@hline\endcsname\relax\arrayrulewidth
  \hrule height\arrayrulewidth}
\rowcolor{lightgray}
\multicolumn{1}{c!{\vrule width 0.8pt}}{\textbf{Mask IoU}} & \textbf{Instances} & \textbf{SAM3 label} & \textbf{SigLIP2 label} \\
\hline\hline
$[0.50,0.60)$ & 108    & 30.56 & 73.15 \\
$[0.60,0.70)$ & 132    & 24.24 & 84.09 \\
$[0.70,0.80)$ & 324    & 33.95 & 82.10 \\
$[0.80,0.90)$ & 1,487  & 26.90 & 78.68 \\
$[0.90,1.00]$ & 9,343  & 23.42 & 88.55 \\
\hdashline
\rowcolor{matchedsummarybg}
\textbf{All matched} & \textbf{11,394} & \textbf{24.25} & \textbf{86.88} \\
\noalign{\setlength{\arrayrulewidth}{1.2pt}%
  \csname adl@hline\endcsname\relax\arrayrulewidth
  \hrule height\arrayrulewidth}
\end{tabularx}
\endgroup
\end{table}


\definecolor{suppoursbg}{HTML}{FFF6EC}
\definecolor{suppgain}{HTML}{C77D43}

\begin{table*}[t]
\centering
\small
\caption{\textbf{Extended mask AP on MARIS.} We report AP$_m$, AP$_l$, and mAP (\%) evaluated locally on the 10,439 validation images. Supervised baselines are sourced from their original benchmark logs, while training-free methods are evaluated locally. Foundation models, including our UOVSAM, remain frozen without target-domain training. \textbf{Bold} entries denote the best performance in each column, with \textcolor{suppgain}{orange} annotations highlighting absolute percentage-point gains over the SAM3 baseline. Superscripts denote specific official inference variants ($^{\dagger}$fixed-$K$ localization, $^{\ddagger}$single-view inference).}
\label{tab:supp_ovis_scale}
\begingroup

\setlength{\tabcolsep}{2pt}
\renewcommand{\arraystretch}{1.2}
\def\suppovisnumwidth{\dimexpr(\textwidth-105pt-20\tabcolsep-0.8pt-2\arrayrulewidth)/9\relax}
\begin{adjustbox}{max width=\textwidth}
\begin{tabular}{p{105pt}!{\vrule width 0.8pt}*{3}{>{\centering\arraybackslash}p{\suppovisnumwidth}}:*{3}{>{\centering\arraybackslash}p{\suppovisnumwidth}}:*{3}{>{\centering\arraybackslash}p{\suppovisnumwidth}}}
\noalign{\setlength{\arrayrulewidth}{1.2pt}%
  \csname adl@hline\endcsname\relax\arrayrulewidth
  \hrule height\arrayrulewidth}
\rowcolor{lightgray}
& \multicolumn{3}{c}{\textbf{Intersection}}
& \multicolumn{3}{|c}{\textbf{Open-Vocabulary}}
& \multicolumn{3}{|c}{\textbf{Overall}} \\
\rowcolor{lightgray}
\multicolumn{1}{c!{\vrule width 0.8pt}}{\multirow{-2}{*}{\textbf{Method}}} & AP$_m\uparrow$ & AP$_l\uparrow$
& \multicolumn{1}{>{\centering\arraybackslash}p{\suppovisnumwidth}}{mAP$\uparrow$}
& \multicolumn{1}{|>{\centering\arraybackslash}p{\suppovisnumwidth}}{AP$_m\uparrow$} & AP$_l\uparrow$
& \multicolumn{1}{>{\centering\arraybackslash}p{\suppovisnumwidth}}{mAP$\uparrow$}
& \multicolumn{1}{|>{\centering\arraybackslash}p{\suppovisnumwidth}}{AP$_m\uparrow$} & AP$_l\uparrow$ & mAP$\uparrow$ \\
\hline\hline
\rowcolor{white}
\multicolumn{10}{l}{\textcolor{gray!80}{\textit{Target-supervised instance segmentation}}} \\
\rowcolor{white}
MARIS-L~\cite{maris} & 29.71 & 63.69 & 62.78 & 41.62 & 55.31 & 54.28 & 37.65 & 58.30 & 57.31 \\
\hline
\rowcolor{white}
\multicolumn{10}{l}{\textcolor{gray!80}{\textit{Source-supervised instance segmentation}}} \\
\rowcolor{white}
EOVSAM~\cite{eovsam} & 31.08 & 55.86 & 54.77 & 33.43 & 42.66 & 41.43 & 32.65 & 47.36 & 46.18 \\
\hline
\rowcolor{white}
\multicolumn{10}{l}{\textcolor{gray!80}{\textit{Training-free instance segmentation}}} \\
\rowcolor{white}
Grounded-SAM2~\cite{groundedsam2} & 4.91 & 3.75 & 3.71 & 6.45 & 4.08 & 3.87 & 5.93 & 3.96 & 3.81 \\
\rowcolor{gray!10}
ZIP~\cite{zip}$^{\dagger}$ & 0.20 & 0.82 & 0.59 & 0.33 & 0.68 & 0.51 & 0.29 & 0.73 & 0.54 \\
\rowcolor{white}
VL-SAM~\cite{vlsam}$^{\ddagger}$ & 0.47 & 4.63 & 4.50 & 1.22 & 3.16 & 2.94 & 0.97 & 3.68 & 3.50 \\
\rowcolor{gray!10}
SAM3~\cite{sam3} & 18.19 & 33.44 & 32.23 & 16.46 & 24.12 & 22.90 & 17.04 & 27.44 & 26.23 \\
\hdashline
\rowcolor{suppoursbg}
\rule[-0.6ex]{0pt}{3ex}\textbf{UOVSAM (Ours)} & \textbf{35.53}{\tiny\color{suppgain}$\uparrow$17.34} & \textbf{72.31}{\tiny\color{suppgain}$\uparrow$38.87} & \textbf{71.06}{\tiny\color{suppgain}$\uparrow$38.83} & \textbf{42.18}{\tiny\color{suppgain}$\uparrow$25.71} & \textbf{70.69}{\tiny\color{suppgain}$\uparrow$46.57} & \textbf{69.48}{\tiny\color{suppgain}$\uparrow$46.58} & \textbf{39.96}{\tiny\color{suppgain}$\uparrow$22.92} & \textbf{71.27}{\tiny\color{suppgain}$\uparrow$43.83} & \textbf{70.04}{\tiny\color{suppgain}$\uparrow$43.82} \\
\noalign{\setlength{\arrayrulewidth}{1.2pt}%
  \csname adl@hline\endcsname\relax\arrayrulewidth
  \hrule height\arrayrulewidth}
\end{tabular}
\end{adjustbox}
\endgroup
\end{table*}

\subsection{Diagnostic Analysis}
\label{sec:supp_diagnostics}

\smallskip
\noindent\textbf{Regional alignment improves label accuracy.}
Frozen SigLIP2 significantly enhances category recognition on SAM3 proposals, overcoming the foundation model's semantic deficit in degraded underwater scenes (\textcolor{mylinkcolor}{Table~\ref{tab:copy_matched}}). By matching high-confidence proposals to ground-truth instances (IoU $\ge$ 0.50), replacing native text prompts with our regional alignment boosts baseline label accuracy from \textbf{24.25\%} to \textbf{86.88\%}. Notably, on extremely precise masks (IoU $\ge$ 0.90), this recognition accuracy surges from \textbf{23.42\%} to \textbf{88.55\%}. The profoundly low native accuracy on highly accurate geometries exposes a fundamental bottleneck, proving that vocabulary-wide regional alignment is essential to correct categorical errors while perfectly preserving SAM3's superior boundaries.

\smallskip
\noindent\textbf{Accurate masks can carry incorrect labels.}
To determine whether underwater segmentation failures stem from poor localization or incorrect classification, \textcolor{mylinkcolor}{Figure~\ref{fig:gallery_maris_match}} isolates pure geometric mask coverage from label correctness across 11,437 MARIS instances. At a stringent IoU threshold of 0.90, SAM3 successfully delineates \textbf{81.7\%} of all annotated targets, yet its native text prompts yield only a \textbf{19.1\%} joint success rate for exact localization and correct classification. Crucially, retaining these exact mask boundaries and independently reclassifying each region with SigLIP2 surges the joint success rate to \textbf{72.3\%}. This profoundly narrowed gap provides empirical justification for UOVSAM's core design: accurately localized yet misclassified regions possess sufficient visual cues for vocabulary-wide recognition, allowing us to preserve exceptional spatial boundaries while entirely replacing native semantic assignments.

\definecolor{suppovssoursbg}{HTML}{FFF6EC}
\definecolor{suppovssgain}{HTML}{C77D43}

\begin{table*}[t]
\centering
\small
\caption{\textbf{Pixel and class accuracy on UOVSBench.} We report aAcc and mAcc (\%) across six target datasets. CLIP-based baselines (ViT-H/14) are sourced from Earth2Ocean~\cite{uovsbench}, while others are evaluated locally. Foundation models, including our UOVSAM, remain frozen without target-domain training. \textbf{Bold} entries denote our method, with \textcolor{suppovssgain}{orange} arrows highlighting absolute percentage-point gains over ActiveSAM.}
\label{tab:ovss_overall}
\setlength{\tabcolsep}{2.6pt}
\renewcommand{\arraystretch}{1.15}

\begin{adjustbox}{max width=\textwidth}

\begin{tabular}{
    l!{\vrule width 0.8pt}
    c c:
    c c:
    c c:
    c c:
    c c:
    c c:
    c c
}
\noalign{\setlength{\arrayrulewidth}{1.2pt}%
  \csname adl@hline\endcsname\relax\arrayrulewidth
  \hrule height\arrayrulewidth}

\rowcolor{lightgray}
& \multicolumn{2}{c}{\textbf{DUT-USEG}}
& \multicolumn{2}{|c}{\textbf{MAS3K}}
& \multicolumn{2}{|c}{\textbf{SUIM}}
& \multicolumn{2}{|c}{\textbf{USIS10K}}
& \multicolumn{2}{|c}{\textbf{USIS16K}}
& \multicolumn{2}{|c}{\textbf{AquaOV255}}
& \multicolumn{2}{|c}{\textbf{Average}} \\
\rowcolor{lightgray}
\multicolumn{1}{c!{\vrule width 0.8pt}}{\multirow{-2}{*}{\textbf{Method}}}
& aAcc$\uparrow$ & \multicolumn{1}{c}{mAcc$\uparrow$}
& \multicolumn{1}{|c}{aAcc$\uparrow$} & \multicolumn{1}{c}{mAcc$\uparrow$}
& \multicolumn{1}{|c}{aAcc$\uparrow$} & \multicolumn{1}{c}{mAcc$\uparrow$}
& \multicolumn{1}{|c}{aAcc$\uparrow$} & \multicolumn{1}{c}{mAcc$\uparrow$}
& \multicolumn{1}{|c}{aAcc$\uparrow$} & \multicolumn{1}{c}{mAcc$\uparrow$}
& \multicolumn{1}{|c}{aAcc$\uparrow$} & \multicolumn{1}{c}{mAcc$\uparrow$}
& \multicolumn{1}{|c}{aAcc$\uparrow$} & mAcc$\uparrow$ \\
\hline\hline
\rowcolor{white}
\multicolumn{15}{l}{\textcolor{gray!60}{\textit{CLIP-based training-free semantic segmentation}}} \\
\rowcolor{white}
ClearCLIP~\cite{clearclip} & 22.69 & 41.83 & 60.53 & 57.64 & 65.21 & 43.88 & 47.83 & 31.80 & 51.34 & 49.07 & 40.75 & 37.93 & 48.06 & 43.69 \\
\rowcolor{gray!10}
SCLIP~\cite{sclip} & 53.60 & 57.53 & 47.95 & 43.11 & 60.57 & 59.04 & 56.09 & 49.84 & 38.90 & 39.92 & 28.72 & 27.14 & 47.64 & 46.10 \\
\rowcolor{white}
ProxyCLIP~\cite{proxyclip} & 50.86 & 55.21 & 64.81 & 56.33 & 75.11 & 67.62 & 70.93 & 50.43 & 53.12 & 52.42 & 41.32 & 38.88 & 59.36 & 53.48 \\
\rowcolor{gray!10}
Trident~\cite{trident} & 42.73 & 51.87 & 64.08 & 58.34 & 75.76 & 66.39 & 71.05 & 49.56 & 57.94 & 56.46 & 45.61 & 43.04 & 59.53 & 54.28 \\
\rowcolor{white}
CorrCLIP~\cite{corrclip} & 54.15 & 55.44 & 62.43 & 57.73 & 76.20 & 70.84 & 75.04 & 54.27 & 57.82 & 56.01 & 44.86 & 41.56 & 61.75 & 55.98 \\
\rowcolor{gray!10}
Earth2Ocean~\cite{uovsbench} & 74.37 & 67.66 & 67.26 & 67.40 & 78.34 & 78.85 & 72.62 & 62.04 & 60.45 & 59.99 & 55.98 & 53.37 & 68.17 & 64.89 \\
\hline
\rowcolor{white}
\multicolumn{15}{l}{\textcolor{gray!60}{\textit{Source-supervised semantic segmentation}}} \\
\rowcolor{white}
DCR-SAM~\cite{dcrsam} & 30.88 & 50.21 & 33.64 & 18.65 & 42.49 & 46.06 & 39.03 & 37.10 & 16.69 & 15.42 & 8.72 & 8.44 & 28.57 & 29.31 \\
\hline
\rowcolor{white}
\multicolumn{15}{l}{\textcolor{gray!60}{\textit{Promptable training-free semantic segmentation}}} \\
\rowcolor{white}
SAM3~\cite{sam3} & 31.04 & 56.38 & 39.17 & 32.17 & 44.51 & 55.13 & 53.81 & 48.06 & 26.08 & 24.98 & 14.35 & 12.16 & 34.83 & 38.15 \\
\rowcolor{gray!10}
ActiveSAM~\cite{activesam} & 28.51 & 52.45 & 35.56 & 30.17 & 32.51 & 36.80 & 50.05 & 39.61 & 24.14 & 23.62 & 14.47 & 12.97 & 30.87 & 32.60 \\
\hdashline
\rowcolor{suppovssoursbg}
\multicolumn{1}{c!{\vrule width 0.8pt}}{\rule[-1.1ex]{0pt}{3.8ex}\textbf{UOVSAM (Ours)}} & \textbf{83.29}{\tiny\color{suppovssgain}$\uparrow$54.8} & \textbf{80.06}{\tiny\color{suppovssgain}$\uparrow$27.6} & \textbf{75.54}{\tiny\color{suppovssgain}$\uparrow$40.0} & \textbf{80.36}{\tiny\color{suppovssgain}$\uparrow$50.2} & \textbf{83.34}{\tiny\color{suppovssgain}$\uparrow$50.8} & \textbf{78.39}{\tiny\color{suppovssgain}$\uparrow$41.6} & \textbf{75.35}{\tiny\color{suppovssgain}$\uparrow$25.3} & \textbf{64.25}{\tiny\color{suppovssgain}$\uparrow$24.6} & \textbf{86.81}{\tiny\color{suppovssgain}$\uparrow$62.7} & \textbf{86.18}{\tiny\color{suppovssgain}$\uparrow$62.6} & \textbf{84.85}{\tiny\color{suppovssgain}$\uparrow$70.4} & \textbf{83.72}{\tiny\color{suppovssgain}$\uparrow$70.8} & \textbf{81.53}{\tiny\color{suppovssgain}$\uparrow$50.7} & \textbf{78.83}{\tiny\color{suppovssgain}$\uparrow$46.2} \\
\noalign{\setlength{\arrayrulewidth}{1.2pt}%
  \csname adl@hline\endcsname\relax\arrayrulewidth
  \hrule height\arrayrulewidth}
\end{tabular}
\end{adjustbox}
\end{table*}

\begin{figure*}[!t]
  \centering
  \includegraphics[width=.94\textwidth]{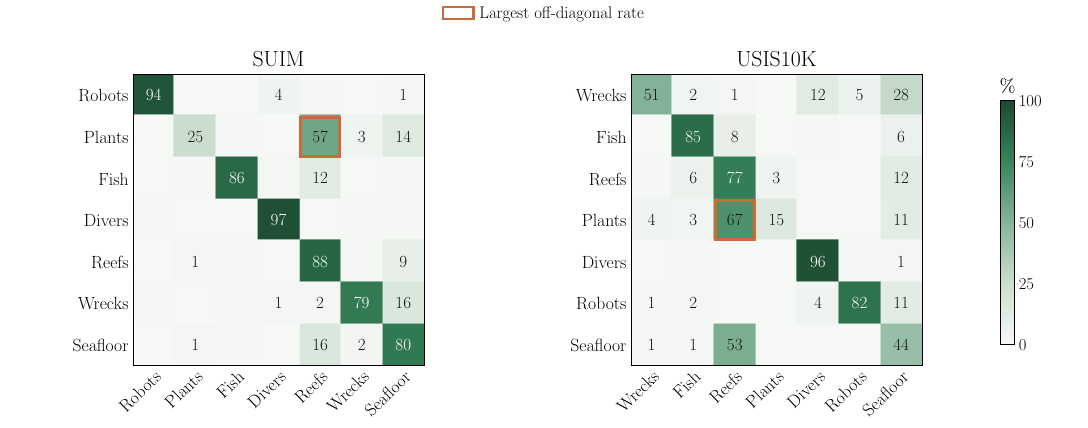}
  \caption{\textbf{Pixel-level category confusion.} Matrices for SUIM and USIS10K where rows sum to 100\% and diagonals show recall. \textcolor{orange}{Orange} boxes highlight the dominant off-diagonal error, revealing a persistent cross-dataset ambiguity between plants and reefs.}
  \label{fig:gallery_ovss_confusions}
\end{figure*}

\smallskip
\noindent\textbf{Pixel-level category confusion.}
When a foundation model predicts an incorrect mask, distinguishing whether the failure is a boundary localization error or a catastrophic semantic misclassification is critical for robust OVSS. \textcolor{mylinkcolor}{Figure~\ref{fig:gallery_ovss_confusions}} visualizes pixel-level confusion matrices to decouple these factors. While UOVSAM achieves outstanding recall for classes like divers (\textbf{97\%} in SUIM, \textbf{96\%} in USIS10K), it exhibits a highly consistent failure pattern regarding plants. In SUIM, only \textbf{25\%} of true plant pixels are correctly identified, with \textbf{57\%} misclassified as reefs/invertebrates. Similarly, in USIS10K, a mere \textbf{15\%} are correctly recalled, while \textbf{67\%} are erroneously assigned to reefs. This cross-dataset regularity yields a precise diagnostic conclusion: a true plant pixel is mathematically more likely to be predicted as a reef than as a plant. Consequently, optimizing future zero-shot models requires enhancing fine-grained discriminative features between specific benthic structures, rather than solely pursuing generic mIoU gains.

\begin{figure*}[!t]
  \centering
  \includegraphics[width=.91\textwidth]{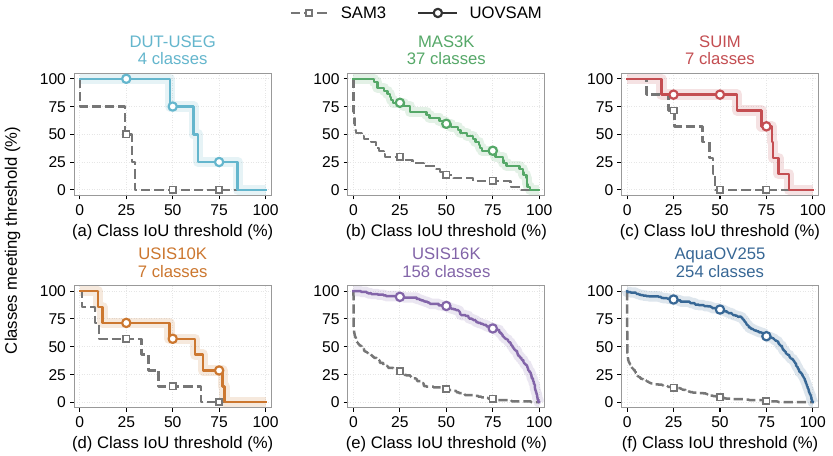}
  \caption{\textbf{Vocabulary coverage across quality thresholds.} The vertical axis displays the percentage of evaluated classes achieving at least the minimum IoU specified on the horizontal axis. Each class counts equally, revealing the true distribution of successful segmentation.}
  \label{fig:gallery_ovss_class_curves}
\end{figure*}

\smallskip
\noindent\textbf{Confidence mass and category choice.}
The regional compatibility vector $\mathcal J_i(c)=g_i p_i(c)$ explicitly allocates native support mass across the full vocabulary. Because $p_i$ lies on the probability simplex,
\begin{equation}
 \sum_c\mathcal J_i(c)=g_i,\qquad
 \frac{g_i}{C}\leq \max_c\mathcal J_i(c)\leq g_i.
\end{equation}
Multiplying by $g_i>0$ gracefully scales the region's relative priority while strictly preserving its category argmax. Crucially, the product of SigLIP2's unnormalized matching potential and its class softmax requires neither a calibrated class posterior nor an independence assumption. This provides a robust, purely operational metric that avoids the pitfalls of strict probabilistic calibration.

\smallskip
\noindent\textbf{Proposition 1 (Arithmetic pooling).}
Let $p_i\in\Delta^{C-1}$ and $\alpha_i\geq0$ with $\sum_i\alpha_i=1$.
The arithmetic pool $r=\sum_i\alpha_i p_i$ uniquely minimizes the forward Kullback-Leibler divergence $\sum_i\alpha_i\operatorname{KL}(p_i\Vert z)$ over $z\in\Delta^{C-1}$~\cite{nielsen2009centroids}.

By setting the pixel-wise weights to $\alpha_i(x)=g_i\widetilde m_i(x)/W(x)$, Proposition 1 directly governs our regional consensus $R_0(\cdot\mid x)$ and local crop completion. Probability averaging differs from averaging logits. For view logits $z^{(v)}$ and distributions $p^{(v)}=\operatorname{softmax}(z^{(v)})$,
\begin{equation}
 \operatorname{softmax}\left(\frac{1}{|\mathcal V|}
             \sum_v z^{(v)}\right)_c
 =
 \frac{\prod_v p^{(v)}(c)^{1/|\mathcal V|}}
      {\sum_d\prod_v p^{(v)}(d)^{1/|\mathcal V|}}.
\end{equation}
Unlike the geometric pooling of standard logit averaging, our arithmetic pooling preserves inclusive category support across visual views without suppressing valid minority evidence.

\smallskip
\noindent\textbf{Proposition 2 (Contextual pooling).}
Let $\bar R$ and $\bar D$ be strictly positive distributions and let $\lambda\in[0,1]$. Define
\begin{equation}
 Q_c=\frac{\bar R_c^{1-\lambda}\bar D_c^\lambda}{Z},
 \qquad Z=\sum_d\bar R_d^{1-\lambda}\bar D_d^\lambda.
\end{equation}
Then $Q$ uniquely minimizes the reverse divergence $(1-\lambda)\operatorname{KL}(z\Vert\bar R) +\lambda\operatorname{KL}(z\Vert\bar D)$ over the simplex~\cite{heskes1997logpool}.

Normalizing the floored distributions prior to pooling changes only class-independent constants, ensuring our implementation perfectly matches Proposition 2. For any two classes $c$ and $d$, this logarithmic pooling guarantees:
\begin{equation}
 \log\frac{Q_c}{Q_d}
 =(1-\lambda)\log\frac{\bar R_c}{\bar R_d}
  +\lambda\log\frac{\bar D_c}{\bar D_d}.
\end{equation}
Agreement on their pairwise ordering survives fusion. Consequently, this mode-seeking operation optimally sharpens the final consensus, with its empirical entropy reduction dynamically reflecting the joint reliability of regional and local context.

\smallskip
\noindent\textbf{Proposition 3 (Cumulative priority decay).}
Candidate $i$ starts with score $s_i^{(0)}=g_i u_i$, where $g_i$ is the native SAM3 confidence and $u_i=\max_c p_i(c)$ is the peak SigLIP2 class probability.
Among the first $t$ selected masks, let $k_i(t)$ count those that share $i$'s reassigned class and overlap it at mask IoU $\geq 0.85$.
Each such selection multiplies the remaining candidate's score by $\rho$, giving
\begin{equation}
 s_i^{(t)} = s_i^{(0)}\,\rho^{k_i(t)} .
 \label{eq:supp_decay}
\end{equation}
With $\rho=0.5$, the first qualifying mask halves the candidate's score and the second reduces it to one quarter of its initial value.

\subsection{Extended Benchmark Results}
\label{sec:supp_extended_results}

\smallskip
\noindent\textbf{Instance size.}
\textcolor{mylinkcolor}{Table~\ref{tab:supp_ovis_scale}} reports COCO mask AP~\cite{coco} for medium and large instances on all 10,439 MARIS validation images.
We evaluate the MARIS-trained ConvNeXt-L checkpoint and apply the COCO-trained EOVSAM~\cite{eovsam} checkpoint to the 115 MARIS categories using its native instance head.
For Grounded-SAM2~\cite{groundedsam2}, we query Grounding DINO-Tiny~\cite{groundingdino} with each class name and pass the top 100 boxes per image to SAM2.1 Hiera-L~\cite{sam2}.
For ZIP~\cite{zip}, we use the released 20-cluster configuration and refine its boxes with SAM-B~\cite{sam}. For VL-SAM~\cite{vlsam}, we use the released single-view model and map the object names generated by CogVLM~\cite{cogvlm} to MARIS categories using CLIP text similarity.
On the Overall split, UOVSAM gains \textbf{22.92} AP points over SAM3 on medium instances and \textbf{43.83} on large instances, reaching \textbf{71.27\%} large-instance AP.
On the Open-Vocabulary split, UOVSAM also exceeds the target-supervised MARIS-L by \textbf{15.37} points in large-instance AP and \textbf{15.20} points in mAP.

\smallskip
\noindent\textbf{Semantic accuracy.}
\textcolor{mylinkcolor}{Table~\ref{tab:ovss_overall}} compares reported Earth2Ocean CLIP baselines against local evaluations of frozen SAM3, COCO-calibrated ActiveSAM~\cite{activesam}, and ADE20K-trained DCR-SAM~\cite{ade20k,dcrsam}. UOVSAM averages \textbf{81.53\%} overall pixel accuracy (aAcc) and \textbf{78.83\%} mean class accuracy (mAcc), delivering massive gains of \textbf{50.7} and \textbf{46.2} percentage points over ActiveSAM. On the challenging USIS16K dataset, UOVSAM reaches \textbf{86.81\%} aAcc, completely eclipsing ActiveSAM (24.14\%) and Earth2Ocean (60.45\%). Overall, our framework ranks first in aAcc across all six datasets and in mAcc on five, trailing Earth2Ocean by a mere 0.46 points on SUIM.

\smallskip
\noindent\textbf{Class coverage across IoU thresholds.}
To assess how broadly the gains extend across the vocabulary, we measure
the fraction of classes whose IoU reaches each threshold, giving every
class equal weight.
As shown in \textcolor{mylinkcolor}{Figure~\ref{fig:gallery_ovss_class_curves}},
more classes reach 50\% IoU with UOVSAM than with SAM3 on all six datasets.
On AquaOV255, 212 of 254 classes reach this threshold with UOVSAM.

\section{Additional Qualitative Results}
\label{sec:supp_qualitative}

\subsection{Instance Segmentation}
\label{sec:supp_qualitative_ovis}
\begin{figure*}[!tp]
\centering
\includegraphics[width=0.95\textwidth,height=.932\textheight,keepaspectratio]{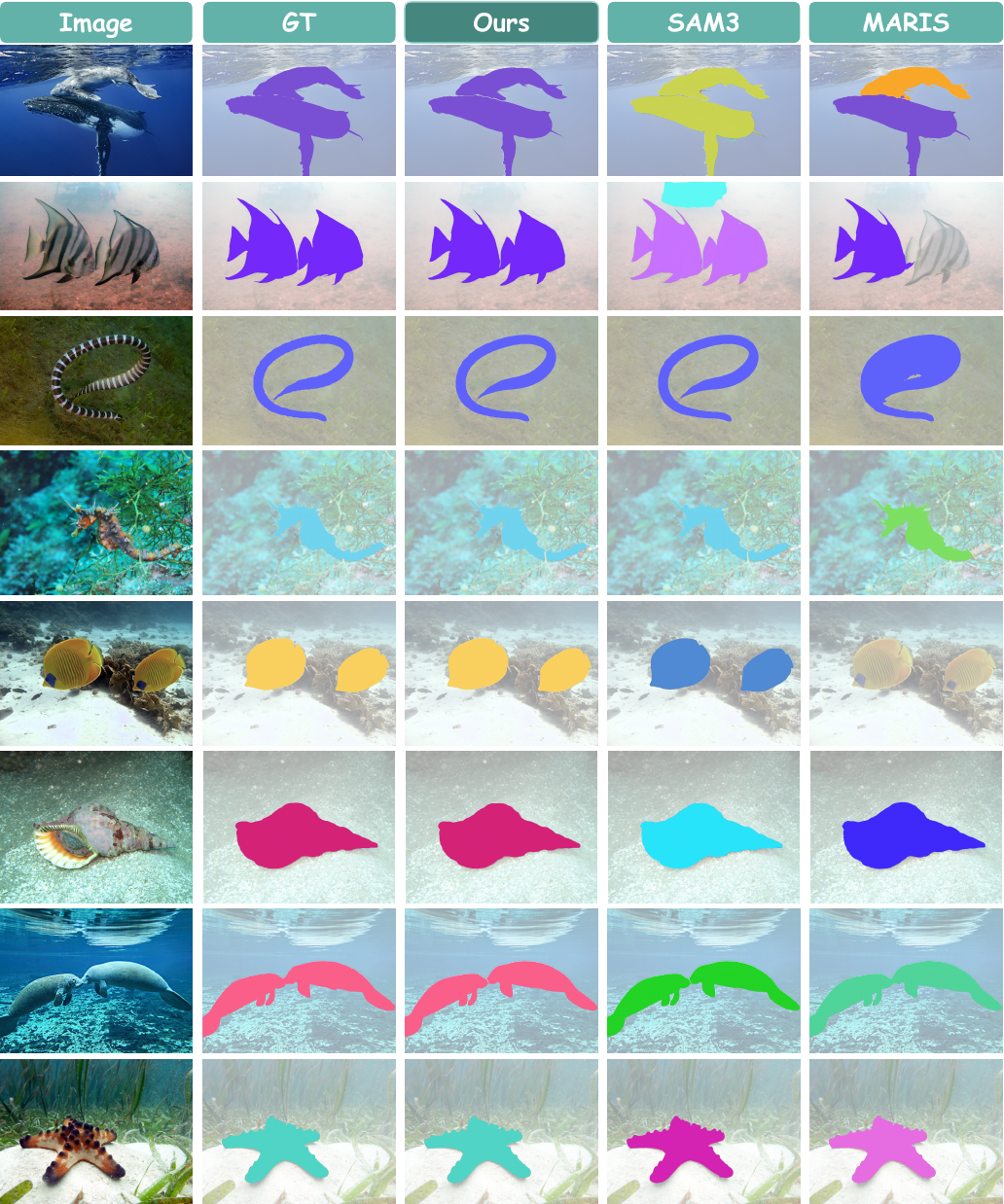}
\caption{\textbf{Open-vocabulary instance segmentation on eight selected MARIS validation images.} These cases show class confusions, missed animals, and boundary errors in MARIS-L predictions. Colors denote classes. We show masks scoring $\geq 0.50$, with higher scores on top. SAM3 uses class-name prompts. MARIS is our ConvNeXt-L reproduction.}
\label{fig:supp_maris_eight}
\end{figure*}

\begin{figure*}[!tp]
\centering
\includegraphics[width=0.95\textwidth,height=.932\textheight,keepaspectratio]{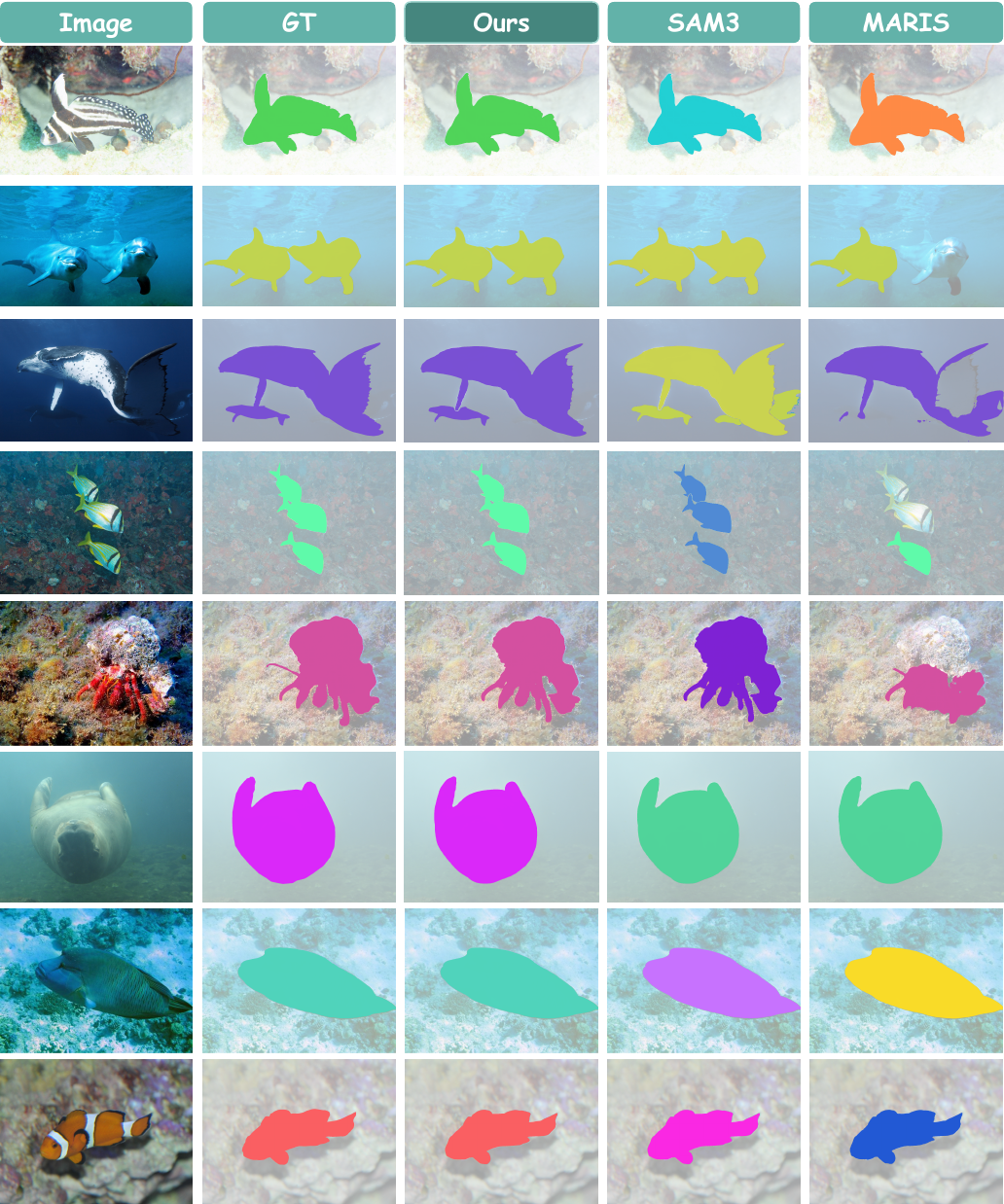}
\caption{\textbf{Open-vocabulary instance segmentation on eight further MARIS validation images.} In row three, MARIS-L misses the smaller humpback whale and excludes part of the larger whale's tail. In row five, it omits most of the hermit crab's shell. }
\label{fig:supp_maris_eight_ii}
\end{figure*}

\textcolor{mylinkcolor}{Figures~\ref{fig:supp_maris_eight} and~\ref{fig:supp_maris_eight_ii}} compare UOVSAM with SAM3 and MARIS-L on MARIS validation images, showing examples where UOVSAM corrects species labels and recovers missed individuals.

\subsection{Semantic Segmentation}
\label{sec:supp_qualitative_ovss}
\begin{figure*}[p]
  \centering
  \includegraphics[width=0.95\textwidth]{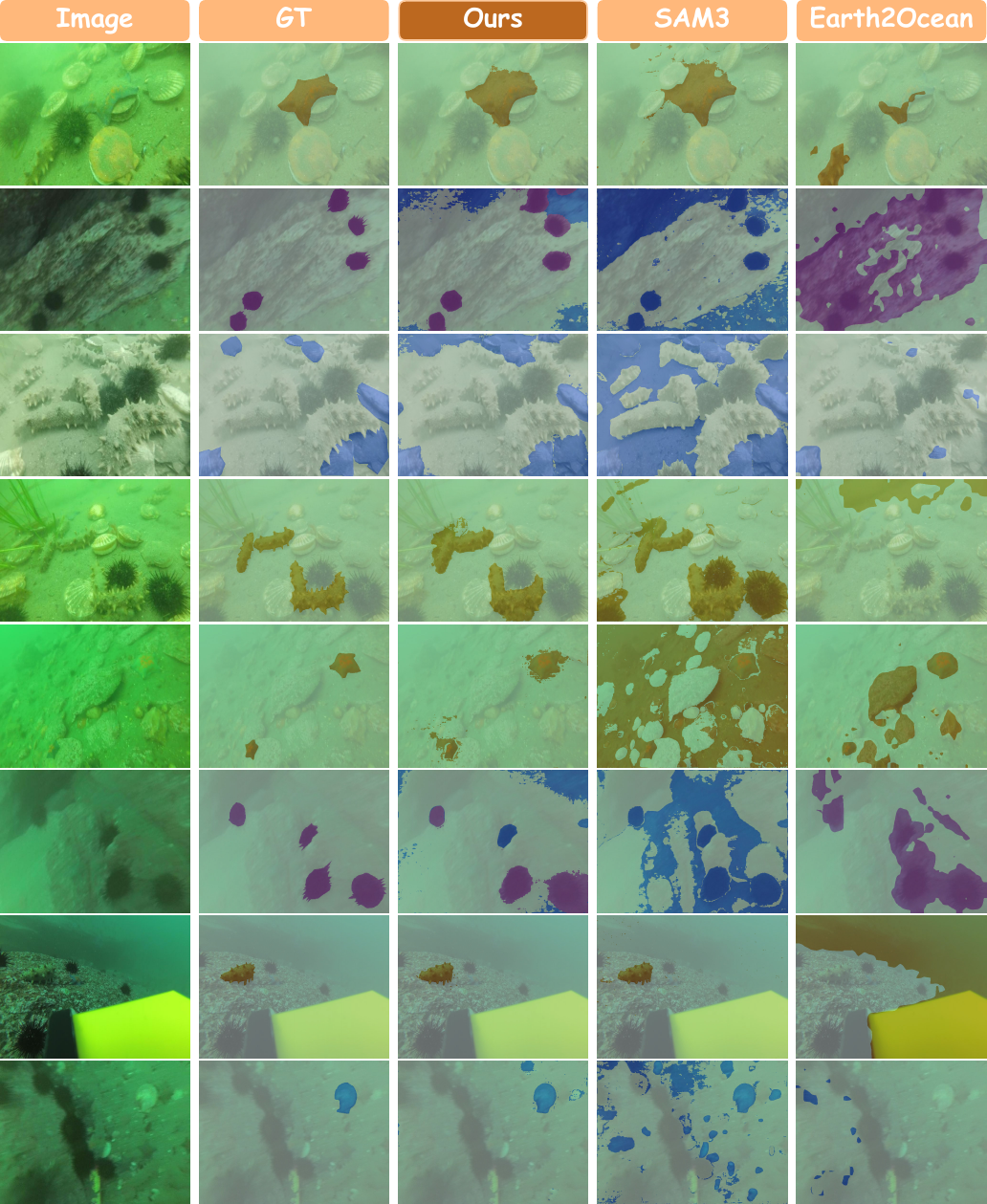}
  \caption{\textbf{Open-vocabulary semantic segmentation on DUT-USEG.} In row six, UOVSAM separates the four annotated sea urchins but labels one as a scallop (blue). Earth2Ocean identifies the urchins and extends their label onto the seabed between them.}
  \label{fig:ovss-qual-dut}
\end{figure*}

\begin{figure*}[p]
  \centering
  \includegraphics[width=0.95\textwidth]{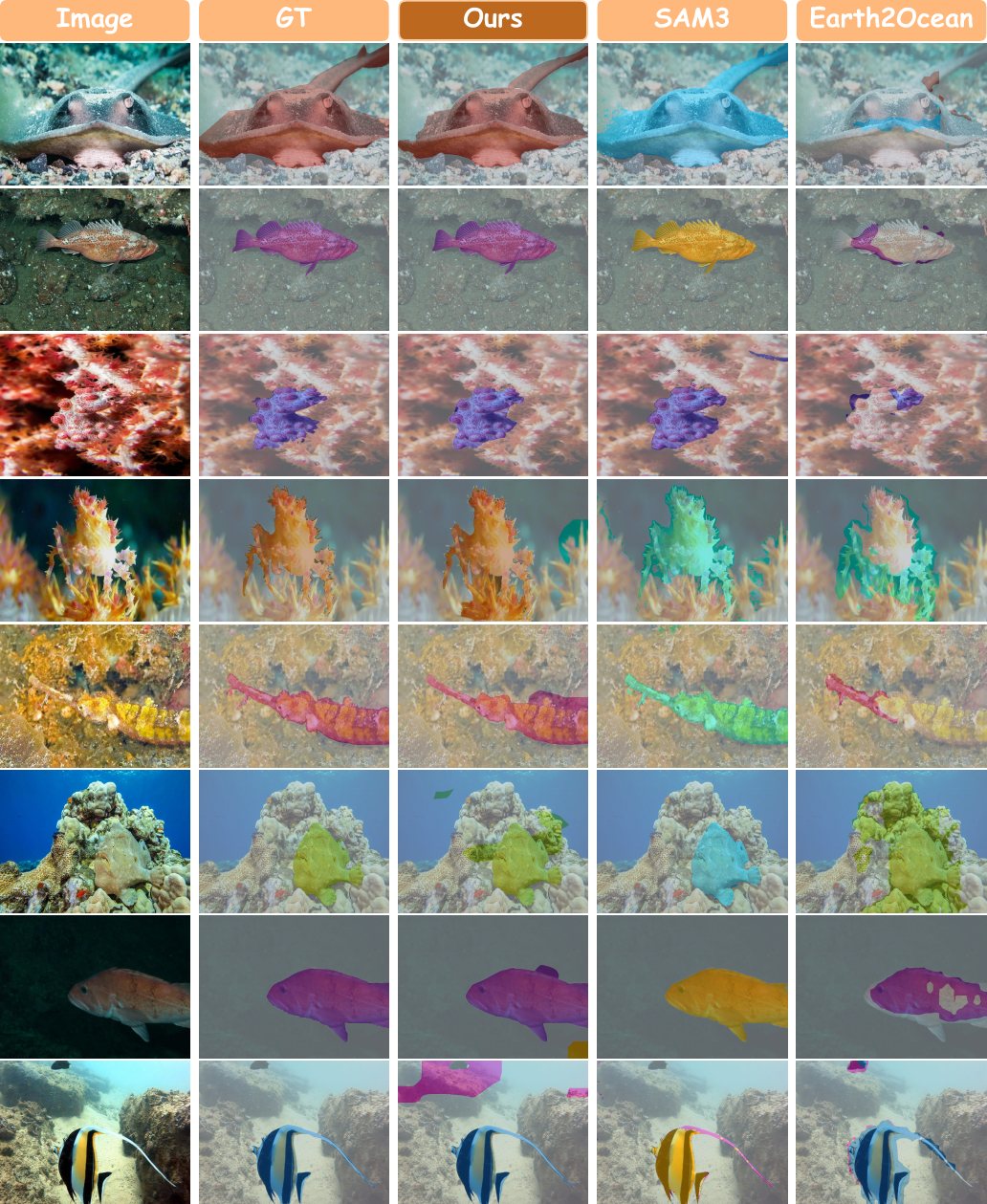}
  \caption{\textbf{Open-vocabulary semantic segmentation on MAS3K.} SAM3 labels the groupers in rows two and seven as piranhas. In row three, both SAM3 and UOVSAM identify the seahorse, while Earth2Ocean recovers only part of it.}
  \label{fig:ovss-qual-mas3k}
\end{figure*}

\begin{figure*}[p]
  \centering
  \includegraphics[width=0.95\textwidth]{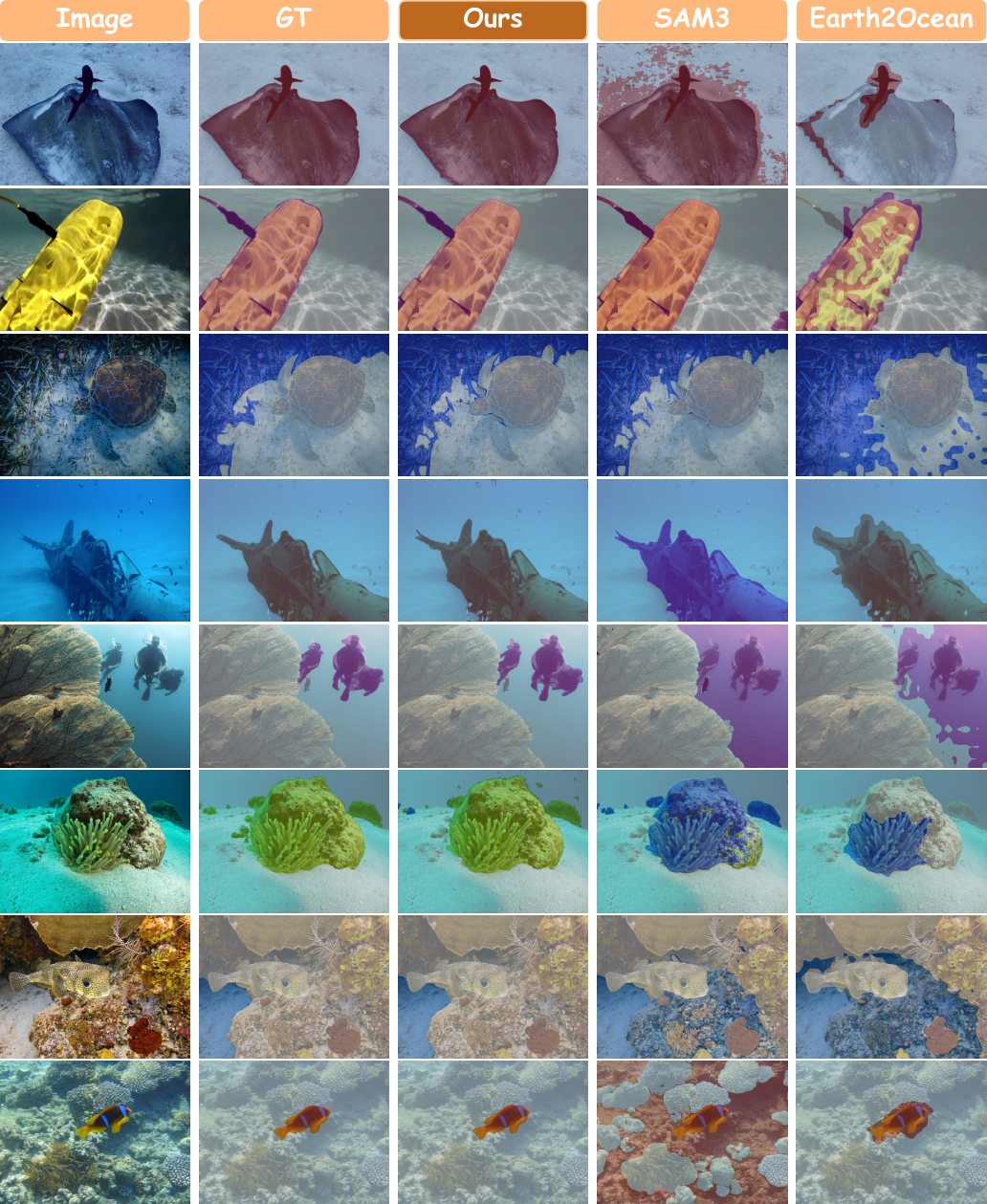}
  \caption{\textbf{Open-vocabulary semantic segmentation on SUIM.} In row five, UOVSAM separates the divers from the open water beside the rock face. SAM3 and Earth2Ocean extend the diver label into the water between and below them.}
  \label{fig:ovss-qual-suim}
\end{figure*}

\begin{figure*}[p]
  \centering
  \includegraphics[width=0.95\textwidth]{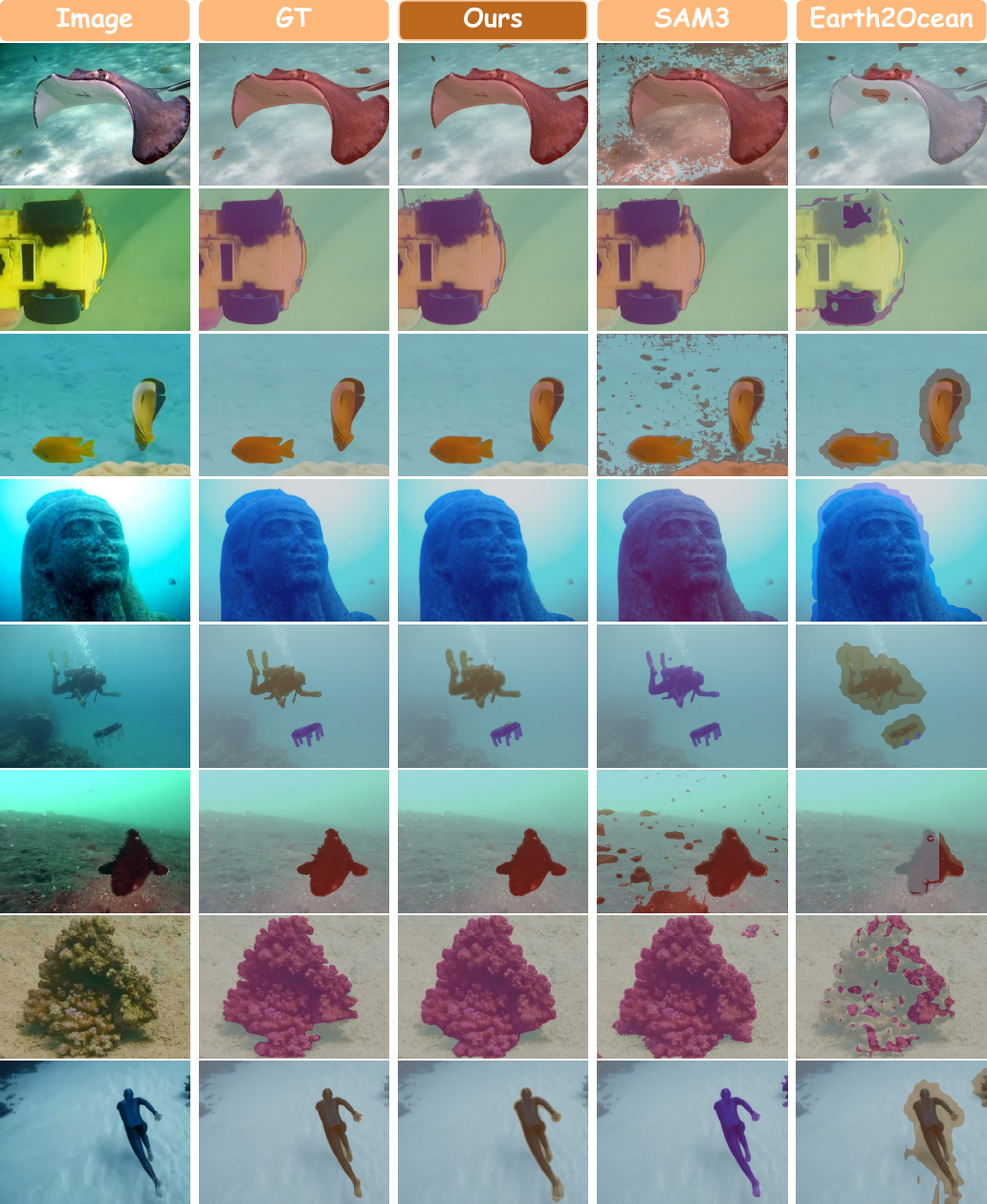}
  \caption{\textbf{Open-vocabulary semantic segmentation on USIS10K.} In the first row, Earth2Ocean assigns the fish label to only a small part of the ray, whereas SAM3 extends it into the surrounding water. UOVSAM follows the outline of both fins.}
  \label{fig:ovss-qual-usis10k}
\end{figure*}

\begin{figure*}[p]
  \centering
  \includegraphics[width=0.95\textwidth]{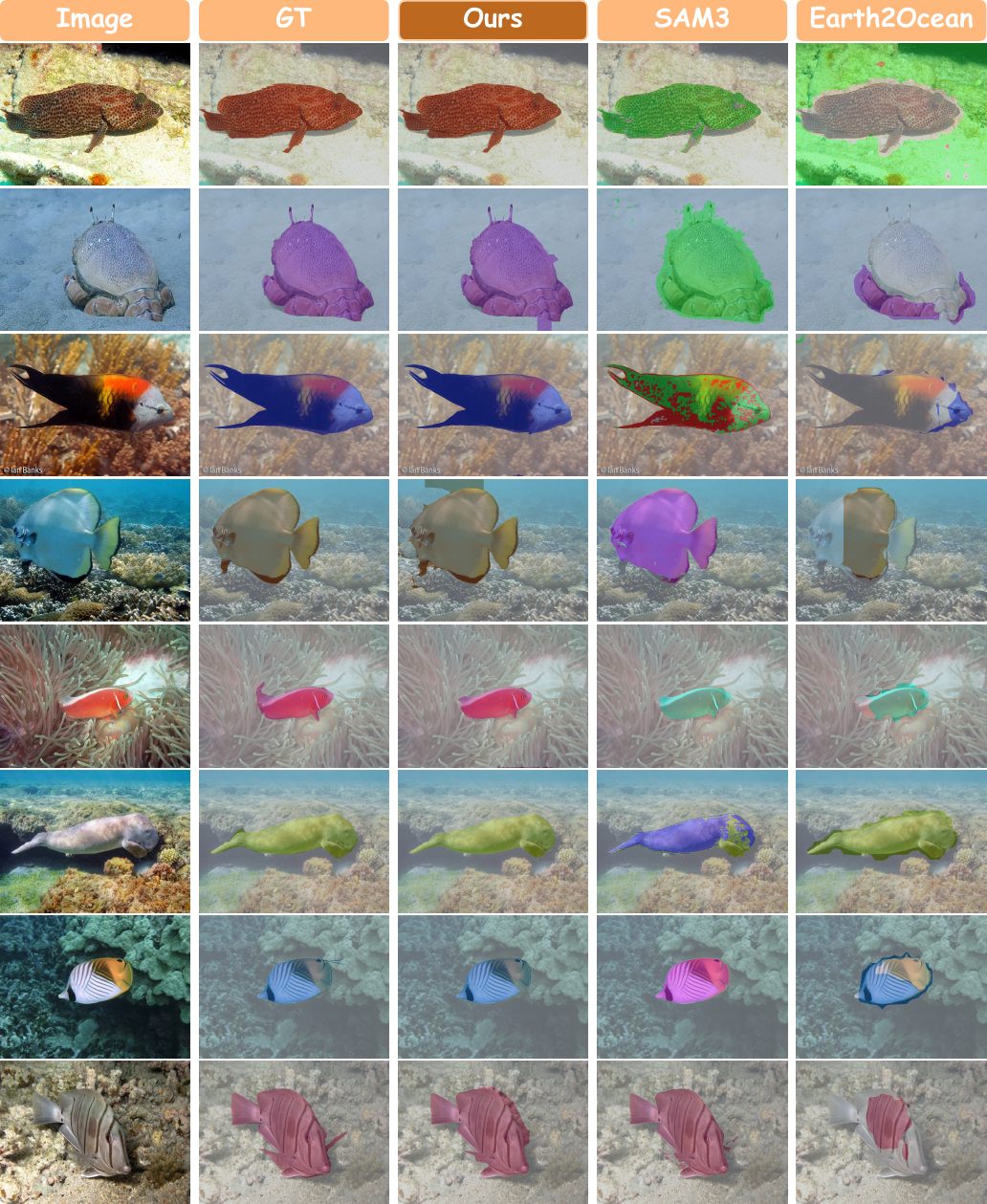}
  \caption{\textbf{Open-vocabulary semantic segmentation on USIS16K.} In row five, SAM3 outlines the pink anemonefish but assigns 86\% of its annotated pixels to the orange skunk clownfish class. UOVSAM assigns the correct species to 89\% of those pixels.}
  \label{fig:ovss-qual-usis16k}
\end{figure*}

\begin{figure*}[p]
  \centering
  \includegraphics[width=0.95\textwidth]{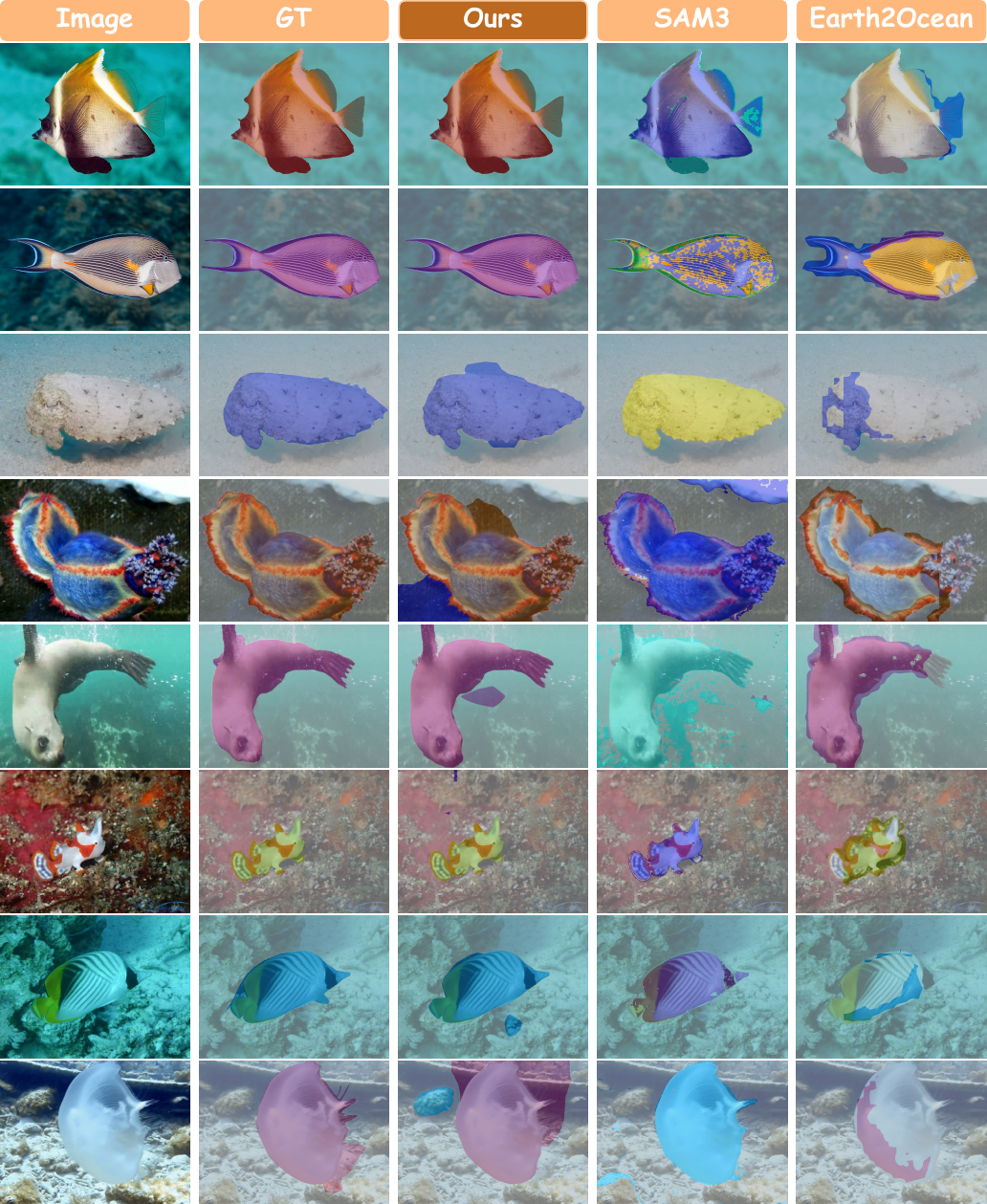}
  \caption{\textbf{Open-vocabulary semantic segmentation on AquaOV255.} In row three, SAM3 assigns the giant clam label to most of the cuttlefish. Earth2Ocean recovers a patch on the left side of the animal. UOVSAM follows nearly its full outline.}
  \label{fig:ovss-qual-aquaov255}
\end{figure*}

\textcolor{mylinkcolor}{Figures~\ref{fig:ovss-qual-dut}--\ref{fig:ovss-qual-aquaov255}} compare UOVSAM with SAM3 and Earth2Ocean across all six UOVSBench datasets. Each figure shows eight images from one dataset, highlighting differences in class assignments and object boundaries.

\stopcontents[uovsamappendix]


\end{document}